\pdfoutput=1
\documentclass[10pt,journal,compsoc]{IEEEtran}

\usepackage[utf8]{inputenc}
\usepackage[T1]{fontenc}
\usepackage{xspace}
\usepackage[dvipsnames]{xcolor}
\usepackage{graphicx}
\usepackage{amsmath}
\usepackage{amssymb}
\usepackage{booktabs}
\usepackage[numbers,sort&compress]{natbib}
\usepackage[hyphens]{url}
\usepackage{microtype}
\usepackage[format=plain,labelformat=simple,labelsep=period,font=footnotesize,labelfont=bf,compatibility=false]{caption}
\usepackage[shortlabels,inline]{enumitem}
\usepackage{tikz}
\usepackage{pgfplots}
\pgfplotsset{compat=1.18}

\setlist[itemize]{noitemsep,leftmargin=*,topsep=0.2em}
\setlist[enumerate]{noitemsep,leftmargin=*,topsep=0.2em}

\renewcommand{\paragraph}[1]{\par\vspace{0.55ex plus 0.25ex minus 0.1ex}\noindent\textbf{#1}\hspace{0.6em}}

\makeatletter
\DeclareRobustCommand\onedot{\futurelet\@let@token\@onedot}
\def\@onedot{\ifx\@let@token.\else.\null\fi\xspace}
\def\eg{\emph{e.g}\onedot}

\def\etal{\emph{et al}\onedot}
\makeatother

\definecolor{linkblue}{rgb}{0.12,0.30,0.58}
\definecolor{hpNavy}{HTML}{1F2A5C}
\definecolor{hpTeal}{HTML}{12897A}
\definecolor{hpPeach}{HTML}{F4B183}
\definecolor{hpGrey}{HTML}{C9CCD3}
\definecolor{hpWarn}{HTML}{B45309}

\newcommand{\stdv}[1]{\,{\scriptsize$\pm$#1}}
\newcommand{\hplogo}[1][1.5em]{\raisebox{-0.3\height}{\includegraphics[height=#1]{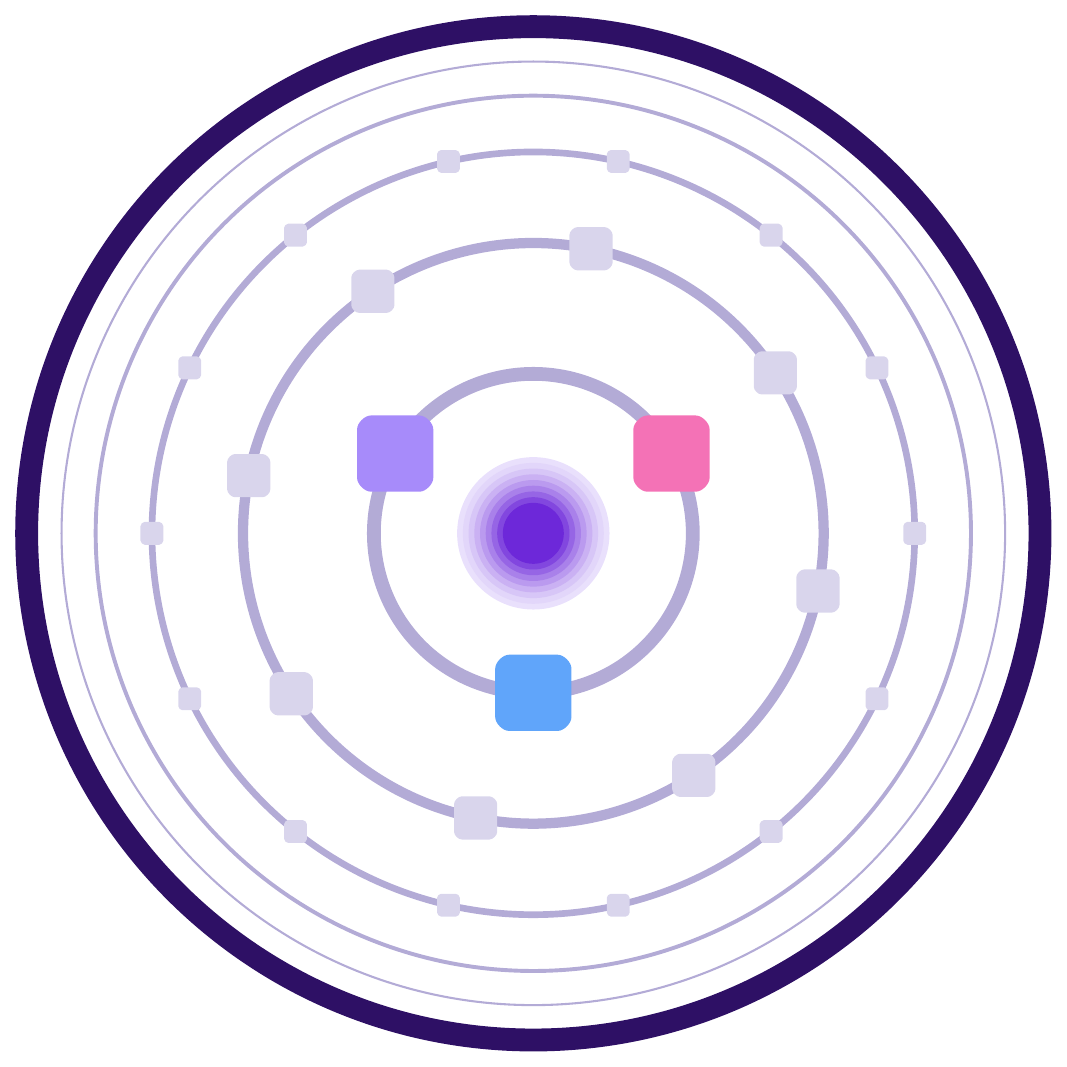}}}

\definecolor{hpvBorder}{HTML}{2E1065}
\definecolor{hpvCentre}{HTML}{6D28D9}
\definecolor{hpvInk}{HTML}{3B3363}
\definecolor{hpvMuted}{HTML}{A9A3C4}
\definecolor{hpvRing}{HTML}{B3ABD6}
\definecolor{hpvGrid}{HTML}{E7E5EE}
\definecolor{hpvHalo}{HTML}{F5F3FF}
\pgfplotsset{
  hp pareto/.style={
    scale only axis, width=\columnwidth-1.15cm, height=4.3cm,
    xlabel={Time to first token (ms)}, ylabel={Rel.\ Acc.\ (\%)},
    font=\sffamily\footnotesize,
    tick label style={font=\sffamily\scriptsize, text=hpvInk, /pgf/number format/assume math mode=true},
    label style={font=\sffamily\footnotesize, text=hpvInk},
    axis line style={hpvInk!80, line width=0.4pt},
    tick style={hpvInk!80, line width=0.4pt},
    major grid style={hpvGrid, line width=0.3pt},
    xmajorgrids, ymajorgrids,
    legend style={font=\sffamily\scriptsize, text=hpvInk, draw=hpvRing, line width=0.3pt, fill=white,
                  fill opacity=0.92, text opacity=1, row sep=-2pt, column sep=1pt, inner sep=1.5pt, nodes={inner xsep=1.5pt}},
    legend cell align=left, legend columns=2,
    legend style={/tikz/every even column/.append style={column sep=4pt}},
    legend image code/.code={\draw[mark repeat=2, mark phase=2, #1] plot coordinates {(0cm,0cm) (0.15cm,0cm) (0.3cm,0cm)};},
    clip mode=individual,
  },
  hp ours/.style={solid, color=hpvCentre, line width=1.5pt, mark=*, mark size=2.1pt,
                  mark options={solid, fill=hpvCentre, draw=white, line width=0.5pt}},
  hp base/.style={solid, color=hpvMuted, line width=0.6pt, mark size=1.9pt,
                  mark options={solid, fill=white, draw=hpvInk, line width=0.55pt}},
  hp fastv/.style={hp base, mark=triangle*},
  hp divprune/.style={hp base, mark=diamond*, mark size=2.2pt},
  hp holov/.style={hp base, mark=pentagon*},
  hp cdpruner/.style={hp base, mark=square*, mark size=1.6pt},
  hp vlmpruner/.style={hp base, mark=triangle*, mark options={solid, fill=white, draw=hpvInk, line width=0.55pt, rotate=180}},
  hp prunesid/.style={hp base, mark=*, mark size=1.6pt},
  hp taskrel/.style={hp base, mark=oplus*, mark size=1.8pt},
  hp dense/.style={only marks, mark=star, mark size=3.2pt, mark options={draw=hpvBorder, line width=0.8pt}},
  hp ref/.style={hpvBorder!60, dashed, line width=0.5pt},
}
\tikzset{hp budget/.style={text=hpvCentre, inner sep=1pt, fill=white, fill opacity=0.75, text opacity=1, rounded corners=1pt}}
\providecommand{\hpbudget}[1]{{\sffamily\scriptsize #1}}

\usepackage[
  breaklinks,
  colorlinks,
  allcolors=linkblue,
  pdftitle={HyperPrune: Hyperbolic Visual Token Pruning for Efficient Multimodal LLMs},
  pdfauthor={Arnau Barrera-Roy et al.}
]{hyperref}

\usepackage[capitalize]{cleveref}
\crefname{section}{Sec.}{Secs.}
\Crefname{section}{Section}{Sections}
\crefname{appendix}{Appendix}{Appendices}
\Crefname{appendix}{Appendix}{Appendices}
\crefname{table}{Tab.}{Tabs.}
\Crefname{table}{Table}{Tables}

\title{\hplogo[1.5em]\,HyperPrune: Hyperbolic Visual\\Token Pruning for Efficient Multimodal LLMs}

\author{%
  Arnau Barrera-Roy$^{1,2}$,
  \`{A}lex Pujol Vidal$^{3}$,
  Micha{\l} Choi\'{n}ski$^{1,2}$,
  Marc Oliu$^{1,2}$,\\
  Sergio Escalera$^{1,2}$,
  Kamal Nasrollahi$^{3}$,
  Thomas B. Moeslund$^{3}$,
  Roy Miles$^{4}$,\\
  Aysim Toker$^{4}$,
  Ismail Elezi$^{4}$,
  Jiankang Deng$^{4}$,
  Albert Clap\'{e}s$^{1,2}$\\[0.6em]
  {\normalsize
  $^{1}$University of Barcelona \quad
  $^{2}$Computer Vision Center \quad
  $^{3}$Aalborg University \quad
  $^{4}$MVP Lab}%
}

\IEEEtitleabstractindextext{%
\begin{abstract}
In Multimodal Large Language Models (MLLMs), visual tokens multiply with image resolution and video length and can make up 95\% of the input token sequence, dominating the prefill latency and the KV cache. While Visual Token Compression can cheaply reduce this overhead, current methods degrade sharply at extreme budgets, where only a small percentage of the token sequence is retained. We find that, at these extreme budgets, the tokens worth keeping are determined by two complementary signals: how much the LLM relies on a token to generate its answer (\emph{reliance}) and how much the token bears on the specific question at hand (\emph{relevance}). Based on this finding, we introduce \textbf{HyperPrune}, a lightweight scorer placed before the LLM that leverages the polar representation of a learned hyperbolic embedding to separate both signals. The radius encodes reliance, self-distilled from the frozen MLLM's attention, and the angle to the question encodes relevance, learned contrastively from answer-grounding boxes. In this curved space the angle and the radius rank different tokens, whereas in a Euclidean embedding trained with the same losses the angle largely repeats the radius. HyperPrune sets a new state of the art at extreme budgets on LLaVA-1.5-7B, LLaVA-1.5-13B and Qwen2.5-VL-7B. With 2.8\% of the visual tokens, it retains 86.9\% of the accuracy of Qwen2.5-VL-7B, 8.2 points above the best competing method, and it transfers zero-shot to video. Its scorer has about 0.1\% of the LLM's parameters, it lowers the time to first token by up to 2.7$\times$, and its KV cache is up to 2.65$\times$ smaller than with in-LLM pruning.
\end{abstract}
}

\begin{document}
\maketitle
\IEEEdisplaynontitleabstractindextext

\begin{figure}[t]
  \centering
  \includegraphics[width=\columnwidth]{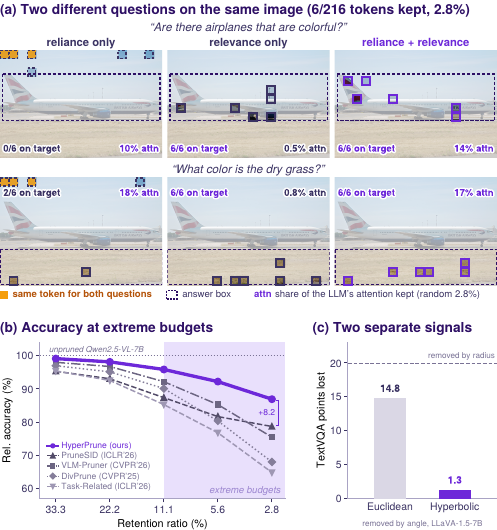}
  \caption{\textbf{At extreme budgets, every kept token has to be one the LLM relies on while remaining relevant to the question.}
    (a) Qwen2.5-VL-7B. By \emph{reliance} $\rho_i$ alone (the radius, distilled from the LLM's attention), half the kept tokens are the same for both questions and most miss the asked object. By \emph{relevance} $\alpha_i$ alone (the angle to the question), all hit it but keep under 1\% of the LLM's attention. HyperPrune combines both and keeps on-target tokens the LLM attends to.
    (b) Accuracy relative to the unpruned Qwen2.5-VL-7B.
    (c) TextVQA points lost on LLaVA-1.5-7B when removing the top-11.1\% tokens by angle (bars) or radius (dashed): the Euclidean angle repeats the radius, the hyperbolic one does not.}
  \label{fig:teaser}
\end{figure}

\section{Introduction}
\label{sec:intro}

In Multimodal Large Language Models (MLLMs), visual tokens can account for up to 95\% of the input token sequence processed by the underlying LLM~\cite{arif2025hired, yang2025topv}, scaling from hundreds or thousands of tokens per image to significantly larger amounts for video~\cite{liu2024llavanext, bai2025qwen25vl}. Since self-attention scales quadratically with sequence length~\cite{vaswani2017attention}, these tokens dominate the prefill latency and the Key-Value (KV) cache~\cite{pope2023scaling, he2025zipvl, lei2026TaskRelated}, making Visual Token Compression (VTC) central to efficient inference. Existing methods select the retained tokens through heuristic proxies, such as attention-based saliency~\cite{chen2024fastv, zhang2025VisPruner}, relevance to the text~\cite{2025sparseVLM, zhang2026CDPruner}, feature diversity~\cite{alvar2025divprune, wen2025DART}, or with lightweight learned selectors conditioned on the instruction~\cite{Song2026EvoComp, lei2026TaskRelated, Gao_2026_CVPR}. Either way, a single signal decides which tokens to keep.

These criteria work well when a large fraction of tokens is kept. With a third of the image tokens, a reasonable ranking retains the evidence the question needs along with other contextual information, and even random selection preserves 95.5\% of the unpruned accuracy on LLaVA-1.5-7B. At extreme budgets, \eg, 11.1\% of the tokens or fewer, every slot counts, and each kept token must meet two conditions at once: the LLM, given the full image, would rely on it to produce the answer (its \emph{reliance}), and it must bear on what the question asks (its \emph{relevance}). Reliance does not imply relevance. For two questions about the same image, the tokens ranked highest by the frozen LLM's answer-time attention overlap substantially (\cref{sec:exp_analysis}). Much of what this attention captures is useful for a general understanding of the image rather than for the question at hand. A ranking by similarity to the question has the opposite problem: it overweights tokens related to the question, filling the budget at the expense of those the LLM draws its answer from. With a single signal per token, current methods trade one condition for the other (\cref{fig:teaser}a), and with a handful of slots their accuracy drops sharply as the budget shrinks (\cref{fig:teaser}b).

To avoid this trade-off, we propose scoring the two conditions with separate signals and letting relevance refine reliance. Reliance changes little with the question and can select the tokens worth considering, while relevance depends on the question and re-ranks them towards the ones it asks about. A token embedded together with the question offers two quantities that match this split. Its distance from the origin, the \emph{radius}, belongs to the token alone and can carry reliance, while its \emph{angle} to the question exists only relative to the question and can carry relevance. Reading each token in this polar form gives one signal per condition from a single embedding.

This polar reading helps only if the angle refines the radius rather than repeating it, which depends on the geometry of the embedding space. In hyperbolic space, the distance between a token and the question splits into a term set by the radius and a term set by the angle (\cref{eq:decoupling}). Training on this distance therefore shapes the angle through its own term and leaves the radius free to carry reliance. A Euclidean embedding with the same architecture and losses offers the same two coordinates, the norm and the cosine angle, but after training its angle largely repeats its norm. We see this by removing, before the LLM, the tokens that each coordinate ranks highest. In the Euclidean embedding, removing the top tokens by angle costs 14.8 TextVQA points on LLaVA-1.5-7B, almost the 19.8 lost by removing the top tokens by radius. In hyperbolic space it costs 1.3 points (\cref{fig:teaser}c), no more than removing random tokens. Unlike the redundant Euclidean coordinates, the hyperbolic angle does not repeat the radius, and dropping it from the score costs accuracy at the tightest budgets (\cref{sec:exp_ablations}).

\textbf{HyperPrune} implements this polar reading as a lightweight scorer between the vision encoder and the LLM (\cref{fig:method}). The visual tokens attend to the question through a small cross-attention network and are then mapped into hyperbolic space. Each coordinate is learned mainly from its own supervision. The radius is self-distilled from the attention that the frozen MLLM computes on the full image. The angle is learned from answer-grounding boxes by a contrastive loss on the distance to the question. Trained once per backbone, the scorer combines the radius and the angle at inference. Our main contributions are:

\begin{itemize}
    \item We identify that, at extreme budgets, a kept token must be both relied on by the LLM and relevant to the question, and propose \textbf{HyperPrune}, a pre-LLM scorer that reads the two as the radius and the angle of a hyperbolic embedding.
    \item HyperPrune is the best method at every extreme budget on three MLLMs and on zero-shot video. With 2.8\% of the visual tokens, it keeps 86.9\% of the accuracy of Qwen2.5-VL-7B, 8.2 points above the best competing method, and it cuts the time to first token by up to 2.7$\times$.
    \item Against a Euclidean scorer with the same architecture, losses and score, the hyperbolic angle does not repeat the radius, and the curvature controls this separation. At 16 tokens, HyperPrune is 1.3 and 1.8 points more accurate on LLaVA-1.5-7B and 13B.
\end{itemize}

\section{Related Work}
\label{sec:related}

\subsection{Multimodal Large Language Models}
\label{sec:related_mllms}
MLLMs extract patch-level representations from pretrained vision encoders~\cite{radford2021clip, zhai2023siglip} and project them through a cross-modal projector~\cite{alayrac2022flamingo, liu2023llava, li2023blip2, zhu2024minigpt} into an autoregressive LLM~\cite{touvron2023llama}. To resolve fine details, recent models ingest high-resolution inputs through dynamic tiling~\cite{liu2024llavanext, chen2024internvl15}, native-resolution encoding~\cite{wang2024qwen2vl, bai2025qwen25vl} and multi-frame sampling~\cite{bai2025qwen25vl}, dramatically increasing the number of visual tokens and pressing the need for VTC.

\subsection{Visual Token Compression}
\label{sec:related_taxonomy}
VTC methods can be characterised along four axes. \\
\textbf{Compression stage.} \emph{Pre-LLM} methods~\cite{bolya2023ToMe, alvar2025divprune, li2025tokenpacker, zhang2025VisPruner, zhang2026CDPruner, zou2026don, fang2026pruneSID, baek2026AgilePruner} reduce the tokens at the vision encoder or projector, so the savings apply to every LLM layer and to the whole KV cache. \emph{Intra-LLM} methods~\cite{chen2024fastv, 2025sparseVLM, lin2025VTW, yang2025topv, Wu_2026_CVPR, wen2026epic, wen2025DART} prune at one or more intermediate LLM layers and pay the full-sequence cost in the preceding layers; some of them, \eg, FastV~\cite{chen2024fastv}, read the LLM's attention maps, making them incompatible with acceleration pipelines such as FlashAttention~\cite{dao2022flashattention}.
\\
\textbf{Training requirement.} \emph{Training-free} methods~\cite{chen2024fastv, alvar2025divprune, zhang2025VisPruner, zou2026don, lin2025VTW, yang2025topv, zhang2026CDPruner, Wu_2026_CVPR, fang2026pruneSID, baek2026AgilePruner} select tokens with heuristic criteria such as attention or feature diversity, whereas \emph{trainable} methods~\cite{li2025tokenpacker, wen2026epic, lei2026TaskRelated, zhang2026HTCVLM, Song2026EvoComp, bulat2026CandC, Gao_2026_CVPR} learn lightweight selection or compression modules. \\
\textbf{Compression mechanism.} Most methods prune a subset of the tokens~\cite{chen2024fastv, arif2025hired, zhang2025VisPruner, lei2026TaskRelated, alvar2025divprune, zhang2026CDPruner, Chen_2026_OTPrune, wen2025DART, fang2026pruneSID, baek2026AgilePruner}; others merge tokens into fewer ones~\cite{bolya2023ToMe, Lei_2026_CVPR, wang2025dymu, shang2025PruMerge, yang2025visionzip, 2025sparseVLM, cho2026RESTORE, yu2026visiontrim, Ma2026ApET, Wu_2026_CVPR}. \\
\textbf{Conditioning.} \emph{Text-agnostic} methods~\cite{bolya2023ToMe, alvar2025divprune, zhang2025VisPruner, fang2026pruneSID, Wu_2026_CVPR, baek2026AgilePruner} judge tokens from visual features alone and as such are invariant to the question, whereas \emph{query-aware} methods~\cite{2025sparseVLM, zhang2026CDPruner, Gao_2026_CVPR, lei2026TaskRelated} condition the selection on the instruction.

Within this taxonomy, HyperPrune prunes before the LLM, so that the savings reach every LLM layer and the whole KV cache. It is also trainable and query-aware, because at extreme budgets each kept token must be both relied on by the LLM and relevant to the question. Training-free methods apply to any backbone, but their hand-crafted criteria degrade sharply at these budgets (\cref{fig:teaser}b). Learned selectors~\cite{Song2026EvoComp, lei2026TaskRelated, Gao_2026_CVPR} learn from the model itself, at the cost of one training run per backbone, but still give each token a single importance score. The closest to ours, Task-Related~\cite{lei2026TaskRelated}, trains this score to match the LLM's attention, the same signal we distill for reliance. Since this attention keeps largely the same tokens for different questions about the same image (\cref{sec:exp_analysis}), a single score learned from it mostly reflects reliance, with little room left for relevance. HyperPrune instead reads reliance and relevance as two separate signals from one embedding.

\subsection{Hyperbolic Geometry in VLMs}
\label{sec:related_hyperbolic}
Hyperbolic spaces grow exponentially in volume with the radius, which lets them embed tree-like structures with low distortion~\cite{nickel2017poincare, ganea2018hnn}. Hyperbolic vision-language models use this to encode concept hierarchies: the radius reflects semantic generality while the angle separates concepts at each level~\cite{desai2023MERU, pal2025HyCoCLIP, Kim2026UNCHA}; this has served hierarchical and multi-modal alignment, unlearning, safety and uncertainty modeling~\cite{ramasinghe2024accept, Vidal_2026_CVPR, Peng2025HyperCLIP, vidal2025hycu, Poppi2025HySAC, Kim2026UNCHA} and image and text retrieval~\cite{Wang2025LearningVisualHierarchies, madhu2026hyprag}. In ViTs, HypTM~\cite{chen2026hyptm} merges tokens inside the encoder by their class attention and their distance to the origin, a training-free hierarchy proxy. In MLLMs, hyperbolic geometry has barely been explored beyond efficient training~\cite{peng2025hyperet} and, to our knowledge, has not been used for visual token compression. HyperPrune imposes no hierarchy: it distills its radius from the MLLM for reliance and adds the angle to the question for relevance. Far from the origin, the hyperbolic distance to the question splits into a radial and an angular term (\cref{eq:decoupling}). Trained on this distance, the angle refines the radius instead of repeating it, whereas in a Euclidean embedding with the same coordinates the trained angle largely repeats the norm (\cref{sec:exp_analysis}).

\section{Method: HyperPrune}
\label{sec:method}

\begin{figure*}[t]
    \centering
    \includegraphics[width=\linewidth]{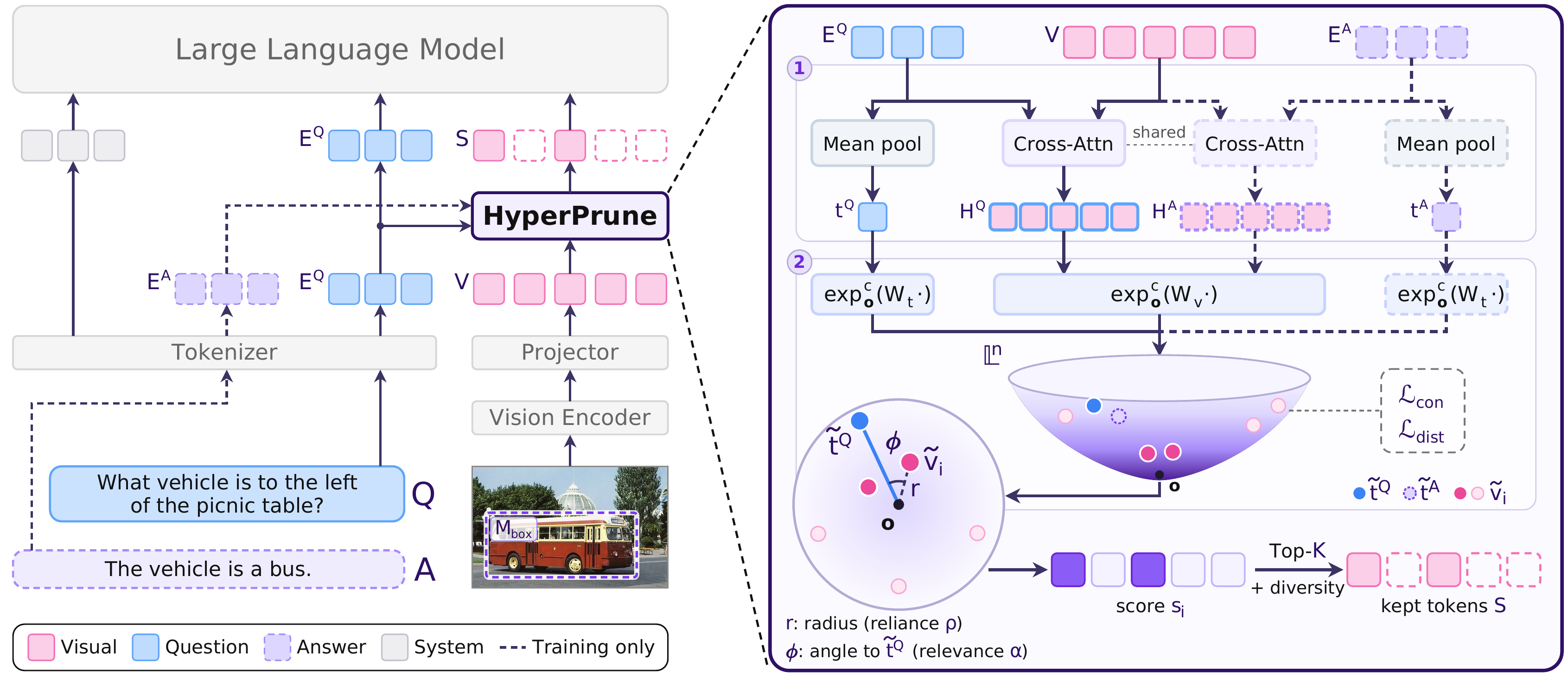}
    \caption{\textbf{Overview of HyperPrune.} \emph{Left:} HyperPrune sits between the visual projector and the LLM. \emph{Right:} (1) the visual tokens attend to the question (and, in training, to the answer), and the text is mean-pooled into anchors; (2) tokens and anchors are lifted onto the Lorentz manifold $\mathbb{L}^n$. Each token is read in polar form: its radius $r$ gives its reliance $\rho$, highest near the origin $\mathbf{o}$, and its angle $\phi$ to the question anchor $\tilde{t}^Q$ gives its relevance $\alpha$. The score $s_i$ combines the two, and a diversity penalty on the angle between tokens skips near-duplicates when the Top-$K$ are kept. Dashed elements are used only during training: the answer branch, which shares all weights with the question branch, and the losses, $\mathcal{L}_{\text{dist}}$ (reliance distilled from the frozen MLLM into the radius) and $\mathcal{L}_{\text{con}}$ (tokens in the answer-grounding box $M_{\text{box}}$ aligned with $\tilde{t}^Q$ and $\tilde{t}^A$).}
    \label{fig:method}
\end{figure*}

HyperPrune is a lightweight scorer inserted between the visual projector and the frozen LLM (see \cref{fig:method}). It embeds the visual tokens and the question in a Lorentz manifold~\cite{desai2023MERU} and reads each token in polar form, its radius for how much the LLM would rely on it, and its angle to the question for how relevant it is. We first explain why pruning at extreme budgets needs relevance to refine reliance (\cref{sec:problem}) and why hyperbolic space suits this reading (\cref{sec:preliminaries}). We then describe the scorer's architecture (\cref{sec:hyperprune_arch}), how each signal is learned (\cref{sec:training_objectives}), and how the two are combined at inference (\cref{sec:inference}).

\subsection{Why Refine Reliance with Relevance?}
\label{sec:problem}

An MLLM encodes an image into visual tokens $V = \{v_i\}_{i=1}^N \subset \mathbb{R}^{d_v}$ using a vision encoder and a projector, and then feeds them to an autoregressive LLM together with the embeddings of the question $E^Q = \{e_j^Q\}_{j=1}^{J_Q}$. A pre-LLM pruning method keeps a subset $S \subset V$ of $K \ll N$ tokens, such that the MLLM answers from $S$ as well as it does from $V$. Searching for $S$ at inference time with hand-crafted proxies of what the LLM needs is costly (\cref{fig:pareto_efficiency}) and becomes unreliable when only a few tokens can be kept (\cref{fig:teaser}b).

At such extreme budgets, pruning needs two signals per token: its \emph{reliance} $\rho_i$, how much the LLM depends on it to answer, and its \emph{relevance} $\alpha_i$, how closely it bears on the question. Reliance sets the base of the ranking, because it captures the tokens the LLM attends to most while generating the answer. However, it changes little with the question. For two questions about the same image with different answers, around half of these tokens stay the same (\cref{sec:exp_analysis}). Relevance alone has the opposite problem. It selects tokens that ground the answer, but almost none of them are tokens the LLM attends to most (\cref{fig:teaser}a). We therefore keep the two signals separate and combine them in a score $s_i = g(\rho_i, \alpha_i)$. This lets relevance refine reliance and steer the ranking toward the question while keeping the tokens the LLM needs most.

\subsection{Why Hyperbolic Geometry?}
\label{sec:preliminaries}
We read both signals as separate coordinates of one embedding of the tokens and the question. The reliance of a token is read from its radius, which belongs to the token alone, and its relevance from its angle to the question, which exists only relative to it. This reading helps only if the trained angle refines the radius rather than repeating it. Hyperbolic space suits this reading because, far from the origin, its distance splits into a radial and an angular term (\cref{eq:decoupling}).

\paragraph{Lorentz model and polar form.}
We use the Lorentz model of hyperbolic space with curvature $-c$ ($c > 0$), $\mathbb{L}^n = \{ \mathbf{x} \in \mathbb{R}^{n+1} : \langle \mathbf{x}, \mathbf{x} \rangle_{\mathbb{L}} = -1/c,\ x_0 > 0 \}$, where $\langle \mathbf{x}, \mathbf{y} \rangle_{\mathbb{L}} = -x_0 y_0 + \langle \mathbf{x}_{\text{space}}, \mathbf{y}_{\text{space}} \rangle$ is the Lorentzian inner product, $\mathbf{x}_{\text{space}} = [x_1, \dots, x_n]$ the spatial coordinates of $\mathbf{x}$, and $\mathbf{o} = [1/\sqrt{c}, \mathbf{0}]$ the origin. The geodesic distance between $\mathbf{x}, \mathbf{y} \in \mathbb{L}^n$ is $d_{\mathbb{L}}(\mathbf{x},\mathbf{y}) = c^{-1/2} \operatorname{arcosh}(-c \langle \mathbf{x}, \mathbf{y} \rangle_{\mathbb{L}})$ (see~\cite{desai2023MERU} for details). In polar form, a point $\mathbf{x}$ is described by its \emph{radius}, its distance to the origin $r(\mathbf{x}) = d_{\mathbb{L}}(\mathbf{x}, \mathbf{o})$, and its \emph{direction}. The angle between two points relative to the origin is
\begin{equation} \label{eq:angle}
    \phi(\mathbf{x},\mathbf{y}) = \arccos \frac{\langle \mathbf{x}_{\text{space}}, \mathbf{y}_{\text{space}} \rangle}{\|\mathbf{x}_{\text{space}}\|_2 \, \|\mathbf{y}_{\text{space}}\|_2}.
\end{equation}

\paragraph{Radius and angle decoupling.}
Consider a visual token $\mathbf{x}$ and a question anchor $\mathbf{y}$ at radii $r(\mathbf{x})$ and $r(\mathbf{y})$, separated by an angle $\phi = \phi(\mathbf{x}, \mathbf{y})$. When both lie far from the origin, $\sqrt{c}\, r(\mathbf{x}), \sqrt{c}\, r(\mathbf{y}) \gg 1$, and $\phi$ is away from $0$, the hyperbolic law of cosines reduces to (\cref{app:sec_decoupling})
\begin{equation} \label{eq:decoupling}
    d_{\mathbb{L}}(\mathbf{x}, \mathbf{y}) \approx r(\mathbf{x}) + r(\mathbf{y}) + \tfrac{2}{\sqrt{c}} \log \sin(\phi / 2).
\end{equation}
The radius and the angle enter the distance additively. An objective on geodesic distances therefore shapes the direction of a token through a term that does not depend on its radius, and leaves the radius free to carry reliance. As $c \to 0$, $\sqrt{c}\, r$ vanishes, $d_{\mathbb{L}}$ tends to the Euclidean distance and the additive form is lost. The question anchors (\cref{sec:hyperprune_arch}) lie far from the origin, at $\sqrt{c}\, r(\tilde{t}^Q) \approx 8.7$ on LLaVA-1.5-7B and $6.1$ on Qwen2.5-VL-7B (\cref{app:sec_decoupling}). We verify in \cref{sec:exp_analysis} that, unlike in a Euclidean embedding, the trained angle does not repeat the radius, and that the curvature controls this separation.

\subsection{Architecture: A Hyperbolic Scorer}
\label{sec:hyperprune_arch}
HyperPrune builds this hyperbolic embedding from the visual tokens $V$, the question embeddings $E^Q$ and, as privileged information available only during training, the answer embeddings $E^A = \{e_j^A\}_{j=1}^{J_A}$ (\cref{fig:method}). The answer conditions a second branch that shares all its weights with the question branch, so training on the answer also updates the scorer used at inference, where only the question branch is run.

In each branch $m \in \{Q, A\}$, the visual tokens attend to the text through a cross-attention layer, $H^m = \{h_i^m\}_{i=1}^N = \operatorname{Cross-Attn}(V, E^m)$, with $V$ as queries and $E^m$ as keys and values. The text $E^m$ is mean-pooled into an anchor $t^m = \frac{1}{J_m} \sum_{j=1}^{J_m} e_j^m$, and linear maps $W_v, W_t$ into the tangent space $T_{\mathbf{o}}\mathbb{L}^n \cong \mathbb{R}^n$, followed by the exponential map at the origin $\exp_{\mathbf{o}}^{c}$, lift both onto $\mathbb{L}^n$:
\begin{equation} \label{eq:expmap}
    \tilde{v}_i^m = \exp_{\mathbf{o}}^{c}(W_v h_i^m), \qquad \tilde{t}^m = \exp_{\mathbf{o}}^{c}(W_t t^m).
\end{equation}
This yields, for each branch, the token set $\tilde{V}^m = \{\tilde{v}_i^m\}_{i=1}^{N} \subset \mathbb{L}^n$ and the anchor $\tilde{t}^m \in \mathbb{L}^n$.

\paragraph{Reliance and relevance from the polar form.}
The radius of a token is the norm of its tangent vector, $r_i^m = d_{\mathbb{L}}(\tilde{v}_i^m, \mathbf{o}) = \|W_v h_i^m\|_2$. We define the reliance of a token as a bounded, decreasing function of its radius,
\begin{equation} \label{eq:uncertainty}
    \rho_i^m = \log\left(1 + \exp(-r_i^m)\right) \in (0, \log 2],
\end{equation}
which takes the form of the hyperbolic uncertainty of~\cite{Kim2026UNCHA} and adds no parameters. It is maximal at the origin and vanishes toward the boundary: tokens the LLM would rely on most are trained to lie closer to the origin, and those it would rely on least toward the boundary. The relevance of a token is read from its angle to the question anchor (\cref{eq:angle}), $\alpha_i = \cos\phi(\tilde{t}^Q, \tilde{v}_i^Q) \in [-1, 1]$.

\subsection{Training: Learning the Two Signals}
\label{sec:training_objectives}

For an image with visual tokens $V$, HyperPrune is trained on task triplets $(Q, A, M_{\text{box}})$, where $Q$ is a question about the image, $A$ its answer, and $M_{\text{box}}$ indexes the tokens inside the bounding box that grounds the answer. Each signal is learned mainly from its own supervision: the radius is self-distilled from the frozen MLLM, and the angle is learned with a contrastive loss that pulls the tokens in $M_{\text{box}}$ toward the anchors of $Q$ and $A$.

\paragraph{Radius: self-distillation from the frozen MLLM.}
A token's reliance is its contribution to the LLM's answer, so we distill it from the unpruned teacher MLLM~\cite{lei2026TaskRelated}. The teacher answers the question from the full image, and gradient-weighted attention explanations (GAE)~\cite{chefer2021generic} trace that answer back to the visual tokens it drew on, giving an attribution $R_i$. Keeping the top half and renormalising yields the target $q_{\text{MLLM}}$ (\cref{app:sec_gae}). The scorer standardises the reliance of each branch over the $N$ tokens of the image to zero mean and unit variance, $z_i^m$, and both student distributions $q^m = \operatorname{Softmax}_i\big(z_i^m / \tau_{\text{dist}}\big)$, at temperature $\tau_{\text{dist}}$, are matched to the teacher:
\begin{equation} \label{eq:loss_dist}
    \mathcal{L}_{\text{dist}} = D_{\text{KL}}(q_{\text{MLLM}} \parallel q^Q) + D_{\text{KL}}(q_{\text{MLLM}} \parallel q^A).
\end{equation}

\paragraph{Angle: contrastive alignment from grounding boxes.}
The relevance of a token depends on the question asked, so we learn it from each question $Q$ paired with the box $M_{\text{box}}$ that grounds its answer. For each triplet, a contrastive loss pulls the tokens of $\tilde{V}^Q$ inside its box toward its question and answer anchors, and pushes all other visual tokens of the mini-batch (the background of the same image and the tokens of the other triplets) away from those anchors. For a mini-batch of $B$ triplets, let $\mathcal{T}_b = \{\tilde{t}_b^Q, \tilde{t}_b^A\}$ be the positive anchors of triplet $b$, $\mathcal{T} = \bigcup_{b=1}^B \mathcal{T}_b$ the pool of all text anchors, and $\mathcal{V}$ the set of all (non-padding) question-conditioned visual tokens of the mini-batch. With the similarity $\operatorname{sim}(\tilde{v}, \tilde{t}) = -d_{\mathbb{L}}(\tilde{v}, \tilde{t}) / \tau$ at a fixed temperature $\tau$, the symmetric loss is
\begin{equation} \label{eq:loss_con}
    \mathcal{L}_{\text{con}} = \frac{1}{4B} \sum_{b=1}^{B} \frac{1}{|M_{\text{box}, b}|} \sum_{i \in M_{\text{box}, b}} \sum_{\tilde{t} \in \mathcal{T}_b} \ell(\tilde{v}_{b,i}^Q, \tilde{t}),
\end{equation}
where $\ell(\tilde{v}, \tilde{t}) = -\log p(\tilde{t} \mid \tilde{v}) - \log p(\tilde{v} \mid \tilde{t})$ combines two directions: with $p(\tilde{t} \mid \tilde{v}) = \operatorname{Softmax}_{\tilde{t}' \in \mathcal{T}}\big[\operatorname{sim}(\tilde{v}, \tilde{t}')\big]_{\tilde{t}}$, a grounding token must identify its own anchor $\tilde{t}$ among the $2B$ anchors of the mini-batch, and with $p(\tilde{v} \mid \tilde{t}) = \operatorname{Softmax}_{\tilde{v}' \in \mathcal{V}}\big[\operatorname{sim}(\tilde{v}', \tilde{t})\big]_{\tilde{v}}$, the anchor must identify this token among all visual tokens of the mini-batch. The factor $\frac{1}{4}$ averages over the two anchors and the two directions. $\mathcal{L}_{\text{con}}$ acts only on $\tilde{V}^Q$, the tokens scored at inference; the answer enters it only through $\tilde{t}^A$.

Although the similarity is a geodesic distance, \cref{eq:decoupling} splits it into a radial and an angular term. Within $p(\tilde{t} \mid \tilde{v})$, the radius of the token is common to all logits and cancels, so this direction shapes only its angle. Within $p(\tilde{v} \mid \tilde{t})$ it does not cancel: grounding tokens are also pulled toward the origin, which raises their reliance. The contrastive objective therefore builds the angle and reinforces the radius of question-relevant tokens, while self-distillation remains the main source of the radius. \Cref{sec:exp_analysis} shows that the two coordinates nonetheless encode different things.

\paragraph{Total objective.}
The scorer is trained on $\mathcal{L}_{\text{total}} = \lambda_{\text{con}} \mathcal{L}_{\text{con}} + \lambda_{\text{dist}} \mathcal{L}_{\text{dist}}$, with loss weights $\lambda_{\text{con}}$ and $\lambda_{\text{dist}}$.

\subsection{Inference: Combining Reliance, Relevance, and Diversity for Pruning}
\label{sec:inference}

At inference, only the question branch is run (we drop the superscript $Q$ on $\tilde{v}_i$ and $\rho_i$), and the answer branch, the teacher and the boxes are not used. To put reliance and relevance on a common scale, we min-max normalise each over the $N$ tokens of the image to $[0,1]$, written $\bar{\rho}_i$ and $\bar{\alpha}_i$, and combine them into the score of \cref{sec:problem}:
\begin{equation} \label{eq:pruning_score}
    s_i = (1 - \beta)\, \bar{\rho}_i + \beta\, \bar{\alpha}_i,
\end{equation}
where $\beta \in [0, 1]$ weighs the angle against the radius.

\paragraph{Diversity term.}
At small budgets, a plain Top-$K$ on $s_i$ spends budget slots on near-duplicates, because neighbouring patches of the same object have almost the same direction and score. Many pruners counter this redundancy~\cite{alvar2025divprune, wen2025DART, Wu_2026_CVPR}. We adapt maximal marginal relevance~\cite{carbonell1998mmr} to penalise each token by its closest higher-scored token, measured with the scorer's own angle $\phi$:
\begin{equation} \label{eq:diversity}
    s_i^{\text{div}} = s_i - \gamma \max_{j:\, s_j > s_i} \exp\!\left(-\frac{\phi(\tilde{v}_i, \tilde{v}_j)^2}{2\sigma^2}\right),
\end{equation}
where $\gamma$ sets the strength of the penalty and $\sigma$ the angular width below which two tokens count as redundant; the top-scored token has no penalty. The $K$ tokens with the highest $s_i^{\text{div}}$ enter the LLM in their original raster order.

\section{Experiments}
\label{sec:experiments}

We start by introducing the setup (\cref{sec:exp_setup}), then we compare to recent methods on three image MLLMs (\cref{sec:exp_sota}), transfer the image-trained scorer to video zero-shot (\cref{sec:exp_video}), and measure the end-to-end latency and memory, including the overhead of our scorer (\cref{sec:exp_efficiency}). We then ablate the losses, the scoring, and the architecture (\cref{sec:exp_ablations}), and evaluate both what the radius and the angle encode and why the hyperbolic space keeps them apart (\cref{sec:exp_analysis}).

\subsection{Experimental Setup}
\label{sec:exp_setup}

\paragraph{Models and benchmarks.} We prune LLaVA-1.5-7B and 13B~\cite{liu2024llava15}, with a fixed grid of 576 visual tokens, and Qwen2.5-VL-7B~\cite{bai2025qwen25vl}, with a variable number of tokens at native resolution up to $\sim$3{,}000 tokens.
We evaluate on GQA~\cite{hudson2019gqa}, TextVQA~\cite{singh2019textvqa}, POPE~\cite{li2023pope} (F1), MME-Perception~\cite{fu2025mme}, ScienceQA-IMG~\cite{lu2022scienceqa} and MMBench-EN~\cite{liu2024mmbench}, and report the relative accuracy (Rel.\ Acc.), which corresponds to the mean over the six benchmarks of each score divided by that of the unpruned model. We keep 192, 128, 64, 32 or 16 of the 576 tokens of LLaVA-1.5 (33.3\% to 2.8\%) and the same ratios on Qwen2.5-VL. We consider as \emph{extreme} ratios $\leq 11.1\%$.

\paragraph{Baselines.} We compare with six training-free methods, FastV~\cite{chen2024fastv}, DivPrune~\cite{alvar2025divprune}, HoloV~\cite{zou2026don}, CDPruner~\cite{zhang2026CDPruner}, VLM-Pruner~\cite{Wu_2026_CVPR} and PruneSID~\cite{fang2026pruneSID}, and with Task-Related Token Compression~\cite{lei2026TaskRelated}, which is trained like HyperPrune and which we re-implement from the paper. Every method runs from its official code in the same GPUs and evaluation harness, \emph{lmms-eval}~\cite{zhang2025lmmseval}. At 5.6\% and 2.8\%, below the budgets their official settings were chosen for, we re-tune the budget-dependent settings of every baseline on the same held-out development sets used to select the hyperparameters of HyperPrune. Trainable methods report mean and standard deviation over 3 seeds.

\paragraph{Implementation details.} The scorer, $\operatorname{Cross-Attn}$, $W_v$ and $W_t$ (\cref{sec:hyperprune_arch}), has 8.4 / 10.5\,M parameters on LLaVA-1.5-7B / 13B and 7.4\,M on Qwen2.5-VL-7B. It is trained once per backbone on $\mathcal{L}_{\text{total}}$ with $\lambda_{\text{dist}} = 12$ and $\lambda_{\text{con}} = 1$ on LLaVA-1.5 and $2$ on Qwen2.5-VL, with the MLLM frozen, from cached visual tokens $V$ and teacher targets $q_{\text{MLLM}}$ for about 123\,k GQA validation triplets $(Q, A, M_{\text{box}})$; one epoch takes 34 / 42 / 20 minutes on one NVIDIA RTX 3090. $V$ and $q_{\text{MLLM}}$ are extracted once per backbone with the full MLLM, in 50 / 89 / 46 GPU-hours. Code and pre-extracted features will be released upon publication.
At inference, $\beta$ (\cref{eq:pruning_score}) is set once per backbone (0.8 / 0.65 / 0.35) and $\gamma = 0.15$, $\sigma = 3^\circ$ (\cref{eq:diversity}) are shared by all backbones, so no setting depends on the budget $K$ and one trained scorer serves every budget.

\subsection{Comparison with the State of the Art}
\label{sec:exp_sota}

\begin{table*}[t]
\centering
\small
\setlength{\tabcolsep}{3.2pt}
\renewcommand{\arraystretch}{0.9}
\begin{tabular}{ll c cccccc c}
\toprule
\textbf{Ratio} & \textbf{Method} & \textbf{Training-Free} & \textbf{GQA} & \textbf{TextVQA} & \textbf{POPE} & \textbf{MME} & \textbf{SQA-IMG} & \textbf{MMB-EN} & \textbf{Rel.\ Acc.\ (\%)} \\
\midrule
100\% & Unpruned & -- & 60.73 & 82.81 & 86.77 & 1696.1 & 88.00 & 83.51 & 100.00 \\
\midrule
\multicolumn{10}{l}{\textbf{Retention ratio: 11.1\%} (64 tokens per 576)} \\
& FastV~\cite{chen2024fastv} {\scriptsize (ECCV '24)} & Yes & 47.42 & 71.29 & 70.60 & 1429.7 & 78.48 & 59.19 & 81.65 \\
& DivPrune~\cite{alvar2025divprune} {\scriptsize (CVPR '25)} & Yes & 56.32 & 65.74 & 79.93 & 1584.5 & 82.65 & 74.48 & 90.13 \\
& HoloV~\cite{zou2026don} {\scriptsize (NeurIPS '25)} & Yes & 54.23 & 49.26 & 77.50 & 1513.3 & 79.42 & 72.42 & 84.05 \\
& VLM-Pruner~\cite{Wu_2026_CVPR} {\scriptsize (CVPR '26)} & Yes & \underline{57.10} & 69.86 & \underline{82.09} & \underline{1621.5} & \textbf{83.74} & \underline{74.66} & \underline{92.19} \\
& PruneSID~\cite{fang2026pruneSID} {\scriptsize (ICLR '26)} & Yes & 55.33 & 55.75 & 80.81 & 1544.4 & \underline{82.90} & 73.11 & 87.39 \\
& Task-Related~\cite{lei2026TaskRelated} {\scriptsize (ICLR '26)} & No & 49.15 & \textbf{77.92} & 69.74 & 1438.0 & 79.64 & 67.81 & 85.31\stdv{0.35} \\
\cmidrule(lr){2-10}
& \textbf{HyperPrune} & No & \textbf{59.13} & \underline{76.99} & \textbf{88.30} & \textbf{1652.1} & 82.88 & \textbf{76.40} & \textbf{95.86}\stdv{0.17} \\
\midrule
\multicolumn{10}{l}{\textbf{Retention ratio: 5.6\%} (32 tokens per 576)} \\
& FastV~\cite{chen2024fastv} {\scriptsize (ECCV '24)} & Yes & 40.62 & 57.70 & 46.27 & 1184.1 & 76.20 & 46.05 & 66.91 \\
& DivPrune~\cite{alvar2025divprune} {\scriptsize (CVPR '25)} & Yes & 51.44 & 51.22 & 71.86 & 1444.9 & 78.98 & 65.12 & 80.38 \\
& HoloV~\cite{zou2026don} {\scriptsize (NeurIPS '25)} & Yes & 50.61 & 36.81 & 71.36 & 1393.9 & 75.76 & 66.32 & 76.29 \\
& VLM-Pruner~\cite{Wu_2026_CVPR} {\scriptsize (CVPR '26)} & Yes & \underline{52.66} & 59.87 & 72.73 & \underline{1536.2} & 81.06 & \underline{72.08} & \underline{85.30} \\
& PruneSID~\cite{fang2026pruneSID} {\scriptsize (ICLR '26)} & Yes & 52.64 & 42.15 & \underline{76.15} & 1468.9 & \textbf{81.85} & 71.13 & 81.69 \\
& Task-Related~\cite{lei2026TaskRelated} {\scriptsize (ICLR '26)} & No & 45.19 & \textbf{71.39} & 58.65 & 1329.4 & 77.00 & 55.81 & 76.82\stdv{0.62} \\
\cmidrule(lr){2-10}
& \textbf{HyperPrune} & No & \textbf{57.67} & \underline{69.90} & \textbf{87.97} & \textbf{1587.6} & \underline{81.11} & \textbf{72.42} & \textbf{92.21}\stdv{0.71} \\
\midrule
\multicolumn{10}{l}{\textbf{Retention ratio: 2.8\%} (16 tokens per 576)} \\
& FastV~\cite{chen2024fastv} {\scriptsize (ECCV '24)} & Yes & 37.00 & 36.42 & 16.51 & 1005.3 & 74.17 & 34.79 & 51.52 \\
& DivPrune~\cite{alvar2025divprune} {\scriptsize (CVPR '25)} & Yes & 45.99 & 36.37 & 57.16 & 1242.3 & 74.27 & 54.38 & 68.05 \\
& HoloV~\cite{zou2026don} {\scriptsize (NeurIPS '25)} & Yes & 46.46 & 28.33 & 63.58 & 1212.8 & 74.07 & 56.53 & 67.89 \\
& VLM-Pruner~\cite{Wu_2026_CVPR} {\scriptsize (CVPR '26)} & Yes & 49.46 & 40.76 & 64.52 & 1342.8 & 78.83 & \underline{66.24} & 75.51 \\
& PruneSID~\cite{fang2026pruneSID} {\scriptsize (ICLR '26)} & Yes & \underline{51.89} & 31.15 & \underline{74.21} & \underline{1445.5} & \textbf{81.46} & \textbf{71.74} & \underline{78.71} \\
& Task-Related~\cite{lei2026TaskRelated} {\scriptsize (ICLR '26)} & No & 40.74 & \underline{59.54} & 37.42 & 1186.6 & 74.62 & 43.84 & 64.89\stdv{1.16} \\
\cmidrule(lr){2-10}
& \textbf{HyperPrune} & No & \textbf{54.81} & \textbf{61.14} & \textbf{87.17} & \textbf{1488.4} & \underline{79.16} & \underline{66.24} & \textbf{86.93}\stdv{0.76} \\
\bottomrule
\end{tabular}
\caption{\textbf{Comparison with the state of the art on Qwen2.5-VL-7B} at native dynamic resolution. Ratios match the LLaVA-1.5 budgets of \cref{tab:sota_llava_extreme}; for the full table see \cref{tab:sota_qwen_full}. POPE: F1; MME: perception score. HyperPrune and Task-Related: mean over 3 training seeds, $\pm$ seed std of Rel.\ Acc. \textbf{Bold}: best; \underline{underline}: second best.}
\label{tab:sota_qwen}
\end{table*}

\begin{table}[t]
\centering
\small
\setlength{\tabcolsep}{3.0pt}
\resizebox{\columnwidth}{!}{%
\begin{tabular}{l ccc ccc}
\toprule
& \multicolumn{3}{c}{\textbf{LLaVA-1.5-7B}} & \multicolumn{3}{c}{\textbf{LLaVA-1.5-13B}} \\
\cmidrule(lr){2-4} \cmidrule(lr){5-7}
\textbf{Method} & \textbf{64} & \textbf{32} & \textbf{16} & \textbf{64} & \textbf{32} & \textbf{16} \\
\midrule
FastV~\cite{chen2024fastv} & 90.10 & 81.39 & 69.43 & 90.39 & 83.55 & 70.99 \\
DivPrune~\cite{alvar2025divprune} & 94.44 & 91.31 & 85.27 & 95.05 & 91.22 & 84.81 \\
HoloV~\cite{zou2026don} & 92.69 & 88.84 & 82.01 & 92.92 & 88.28 & 81.42 \\
CDPruner~\cite{zhang2026CDPruner} & \underline{96.43} & \underline{94.70} & \underline{92.04} & 96.47 & \underline{94.89} & \underline{92.16} \\
VLM-Pruner~\cite{Wu_2026_CVPR} & 95.61 & 90.56 & 78.26 & \underline{97.09} & 93.50 & 85.16 \\
PruneSID~\cite{fang2026pruneSID} & 94.49 & 90.32 & 84.96 & 94.81 & 90.89 & 84.31 \\
Task-Related~\cite{lei2026TaskRelated} & 92.39 & 87.83 & 79.70 & 91.30 & 83.08 & 66.65 \\[-3pt]
 & {\scriptsize$\pm$0.20} & {\scriptsize$\pm$0.67} & {\scriptsize$\pm$1.43} & {\scriptsize$\pm$0.19} & {\scriptsize$\pm$0.14} & {\scriptsize$\pm$1.38} \\
\midrule
\textbf{HyperPrune} & \textbf{97.27} & \textbf{95.73} & \textbf{94.09} & \textbf{97.33} & \textbf{96.16} & \textbf{93.36} \\[-3pt]
 & {\scriptsize$\pm$0.17} & {\scriptsize$\pm$0.11} & {\scriptsize$\pm$0.34} & {\scriptsize$\pm$0.16} & {\scriptsize$\pm$0.22} & {\scriptsize$\pm$0.33} \\
\bottomrule
\end{tabular}%
}
\caption{\textbf{LLaVA-1.5 at extreme budgets}: Rel.\ Acc.\ (\%) at 64 / 32 / 16 of the 576 tokens (11.1 / 5.6 / 2.8\%). HyperPrune and Task-Related: mean over 3 training seeds, seed std below. Per-benchmark scores and the 192 / 128 budgets are reported in \cref{app:sec_sota_full} (\cref{tab:sota_llava,tab:sota_llava13b}). \textbf{Bold}: best; \underline{underline}: second best.}
\label{tab:sota_llava_extreme}
\end{table}

\paragraph{Extreme budgets.} HyperPrune is the best method at every extreme budget on the three backbones, and its margin grows as the budget shrinks (\cref{fig:teaser}b, \Cref{tab:sota_qwen,tab:sota_llava_extreme}). Over all five budgets and six benchmarks (\cref{app:sec_sota_full}), it is first or second in 72 of the 90 scores, against 43 for the next most consistent baseline, VLM-Pruner~\cite{Wu_2026_CVPR}. VLM-Pruner is ahead on LLaVA-1.5 at 192 and 128 tokens, by at most 0.96 points, but collapses to 78.3\% at 16 tokens on LLaVA-1.5-7B, 15.8 points behind HyperPrune. On Qwen2.5-VL-7B, the largest gains over the training-free methods are on POPE and TextVQA, whose questions point to a specific object or piece of text, with +13.0 F1 and +20.4 points at 2.8\%. On POPE, HyperPrune also stays above the unpruned model at every extreme budget on Qwen2.5-VL-7B and LLaVA-1.5-7B.

\paragraph{A trained baseline.} Task-Related~\cite{lei2026TaskRelated} is the baseline that controls for training. As HyperPrune it runs before the LLM and distills the same teacher, the LLM's attention maps. It predicts this teacher as one scalar per token, with a convolutional head on first-layer attention, while HyperPrune cross-attends the visual tokens to the question and learns the teacher as the radius and the relevance to the question as the angle. The two are also trained on different data. Together, these differences give HyperPrune a lead that grows as the budget shrinks, reaching +14.4 / +26.7 / +22.0 points at the smallest budget on LLaVA-1.5-7B / 13B and Qwen2.5-VL-7B. On Qwen2.5-VL-7B TextVQA, Task-Related is ahead at 11.1\% and 5.6\% and 1.6 points behind at 2.8\%.

\subsection{Zero-Shot Transfer to Video}
\label{sec:exp_video}

\begin{table}[t]
\centering
\small
\setlength{\tabcolsep}{3.5pt}
\resizebox{\columnwidth}{!}{%
\begin{tabular}{ll ccc c}
\toprule
\textbf{Ratio} & \textbf{Method} & \textbf{MVBench}~\cite{li2024mvbench} & \textbf{Video-MME}~\cite{fu2025videomme} & \textbf{LongVideoBench}~\cite{wu2024longvideobench} & \textbf{Rel.\ Acc.\ (\%)} \\
\midrule
100\% & Unpruned & 67.33 & 61.15 & 58.41 & 100.00 \\
\midrule
11.1\% & Random & 61.03 & 54.96 & 52.88 & 90.35 \\
& FastV~\cite{chen2024fastv} & 60.48 & 55.33 & 49.07 & 88.10 \\
& DivPrune~\cite{alvar2025divprune} & 62.45 & 54.26 & 54.38 & 91.53 \\
& VLM-Pruner~\cite{Wu_2026_CVPR} & \underline{63.13} & \underline{56.41} & \underline{54.60} & \underline{93.16} \\
& Task-Related~\cite{lei2026TaskRelated} & 60.78 & 54.86 & 48.42 & 87.63\stdv{0.27} \\
& \textbf{HyperPrune} & \textbf{63.98} & \textbf{58.25} & \textbf{55.07} & \textbf{94.85}\stdv{0.20} \\
\midrule
5.6\% & Random & 58.13 & 52.59 & 51.01 & 86.56 \\
& FastV~\cite{chen2024fastv} & 53.88 & 52.00 & 45.33 & 80.88 \\
& DivPrune~\cite{alvar2025divprune} & 60.10 & 52.70 & 51.31 & 87.77 \\
& VLM-Pruner~\cite{Wu_2026_CVPR} & \underline{60.73} & \underline{54.44} & \textbf{53.18} & \underline{90.09} \\
& Task-Related~\cite{lei2026TaskRelated} & 56.14 & 52.54 & 46.15 & 82.77\stdv{0.37} \\
& \textbf{HyperPrune} & \textbf{61.58} & \textbf{55.91} & \underline{52.88} & \textbf{91.15}\stdv{0.31} \\
\midrule
2.8\% & Random & 54.08 & 50.81 & 49.29 & 82.60 \\
& FastV~\cite{chen2024fastv} & 47.10 & 48.30 & 44.73 & 75.17 \\
& DivPrune~\cite{alvar2025divprune} & 57.38 & 49.93 & 49.07 & 83.62 \\
& VLM-Pruner~\cite{Wu_2026_CVPR} & \underline{57.48} & \underline{52.70} & \underline{50.94} & \underline{86.25} \\
& Task-Related~\cite{lei2026TaskRelated} & 51.88 & 49.64 & 44.75 & 78.29\stdv{0.26} \\
& \textbf{HyperPrune} & \textbf{58.97} & \textbf{54.16} & \textbf{51.86} & \textbf{88.31}\stdv{0.31} \\
\bottomrule
\end{tabular}%
}
\caption{\textbf{Zero-shot transfer to video} on Qwen2.5-VL-7B. Benchmark columns: accuracy (\%); Rel.\ Acc.: mean, over the three benchmarks, of each score relative to the unpruned model. HyperPrune and Task-Related: mean over 3 training seeds, $\pm$ seed std of Rel.\ Acc. \textbf{Bold}: best; \underline{underline}: second best.}
\label{tab:video_transfer}
\end{table}

Video multiplies the number of visual tokens per query, which is where extreme budgets are needed most. We apply the image-trained Qwen2.5-VL-7B scorer to video zero-shot, without any video training, so every frame is scored with the same radius and angle, and a single global budget is kept over all frames. As in image benchmarks, HyperPrune has the best Rel.\ Acc.\ at every extreme ratio (\cref{tab:video_transfer}). Task-Related~\cite{lei2026TaskRelated}, also trained on images, falls below random selection at every ratio, as does FastV~\cite{chen2024fastv}.

\subsection{Computational Efficiency}
\label{sec:exp_efficiency}

\begin{figure}[t]
\centering
\begin{tikzpicture}
\begin{axis}[hp pareto, height=2.3cm, xmin=80, xmax=285, ymin=77.5, ymax=100.6, xtick={100,150,200,250}, ytick={70,80,90,100}, legend pos=south east]
  \addplot[hp ref, forget plot] coordinates {(80,100) (285,100)};
  \addplot[hp fastv] table[row sep=\\] {x y\\ 108.4 81.39\\ 126.0 90.10\\ 134.8 94.95\\ 161.5 96.71\\};
  \addlegendentry{FastV}
  \addplot[hp divprune] table[row sep=\\] {x y\\ 89.9 85.27\\ 90.5 91.31\\ 114.5 94.44\\ 124.5 96.59\\ 159.1 97.87\\};
  \addlegendentry{DivPrune}
  \addplot[hp holov] table[row sep=\\] {x y\\ 85.2 82.01\\ 85.1 88.84\\ 108.3 92.69\\ 117.0 95.62\\ 147.4 96.53\\};
  \addlegendentry{HoloV}
  \addplot[hp cdpruner] table[row sep=\\] {x y\\ 102.6 92.04\\ 110.6 94.70\\ 143.9 96.43\\ 190.1 97.62\\ 253.1 98.37\\};
  \addlegendentry{CDPruner}
  \addplot[hp vlmpruner] table[row sep=\\] {x y\\ 105.7 78.26\\ 111.8 90.56\\ 137.0 95.61\\ 154.5 98.21\\ 191.5 98.88\\};
  \addlegendentry{VLM-Pruner}
  \addplot[hp prunesid] table[row sep=\\] {x y\\ 96.2 84.96\\ 92.6 90.32\\ 121.5 94.49\\ 205.7 95.82\\ 227.8 96.56\\};
  \addlegendentry{PruneSID}
  \addplot[hp taskrel] table[row sep=\\] {x y\\ 91.3 79.70\\ 92.8 87.83\\ 113.8 92.39\\ 120.2 95.22\\ 152.0 97.18\\};
  \addlegendentry{Task-Related}
  \addplot[hp ours] table[row sep=\\] {x y\\ 92.5 94.09\\ 93.1 95.73\\ 114.8 97.27\\ 121.9 98.07\\ 153.5 98.66\\};
  \addlegendentry{\textbf{HyperPrune}}
  \addplot[hp dense] coordinates {(249.7,100)};
  \addlegendentry{Unpruned}
  \node[hp budget, anchor=west]       at (axis cs:92.5,94.09) {{\sffamily\tiny 16}};
  \node[hp budget, anchor=south east] at (axis cs:93.1,95.73) {{\sffamily\tiny 32}};
  \node[hp budget, anchor=south east] at (axis cs:114.8,97.27) {{\sffamily\tiny 64}};
  \node[hp budget, anchor=south west] at (axis cs:121.9,98.07) {{\sffamily\tiny 128}};
  \node[hp budget, anchor=south west] at (axis cs:153.5,98.66) {{\sffamily\tiny 192}};
\end{axis}
\end{tikzpicture}
\caption{\textbf{Accuracy vs.\ time to first token on LLaVA-1.5-7B.} Each line joins the five budgets of one method (labels: HyperPrune tokens; the 16-token point of FastV, 69.4\%, is below the axis); Rel.\ Acc.\ from \cref{tab:sota_llava}. Qwen2.5-VL-7B: \cref{fig:pareto_qwen}.}
\label{fig:pareto_efficiency}
\end{figure}
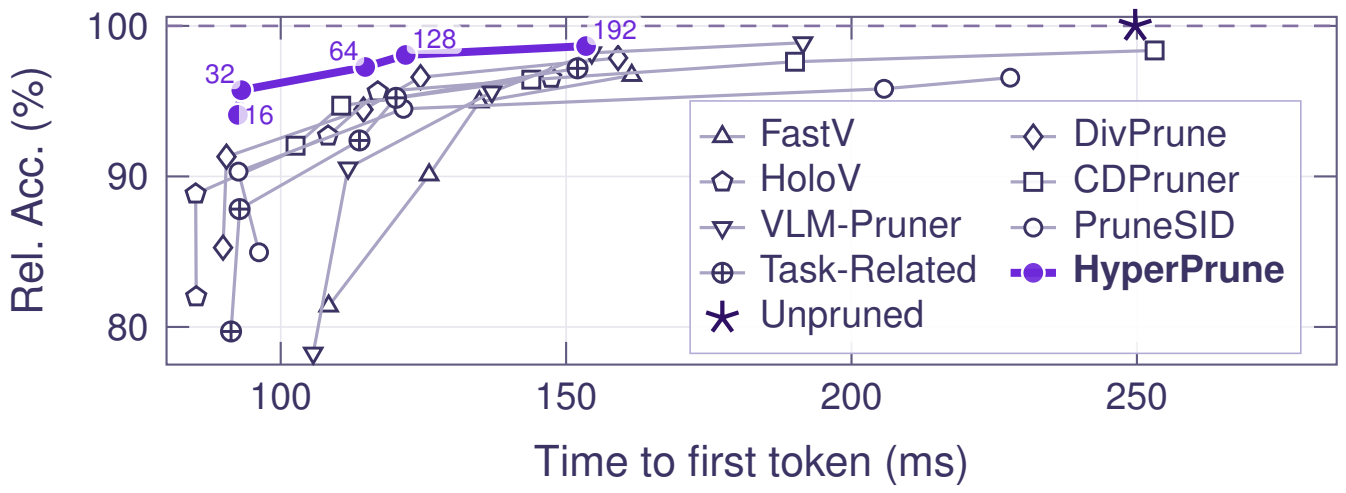

At equal budget, every pre-LLM method feeds the LLM the same number of tokens, so prefill, KV cache and each decoding step cost the same, differing only in the token selection stage. We therefore report the time to first token (TTFT), which covers the vision tower, the selection and the prefill. HyperPrune lies on the accuracy--TTFT Pareto front at every budget on both backbones (\cref{fig:pareto_efficiency}, \cref{fig:pareto_qwen}). It lowers TTFT by up to 2.70$\times$ on LLaVA-1.5-7B and by 1.52$\times$ on Qwen2.5-VL-7B. Its scorer takes a constant 6.6\,ms on LLaVA-1.5-7B and 8.3\,ms on Qwen2.5-VL-7B at any budget, while the inference-time search of CDPruner~\cite{zhang2026CDPruner} and PruneSID~\cite{fang2026pruneSID} takes 48.7 and 23.1\,ms at 64 tokens on LLaVA-1.5-7B. DivPrune~\cite{alvar2025divprune}, HoloV~\cite{zou2026don} and Task-Related~\cite{lei2026TaskRelated} select faster, but they score 4--14 points lower in Rel.\ Acc.\ at 16 and 32 tokens. Intra-LLM methods (FastV~\cite{chen2024fastv}, VLM-Pruner~\cite{Wu_2026_CVPR}) keep every visual token up to their pruning layer, so their KV cache is up to 2.65$\times$ ours on 2048-token Qwen2.5-VL-7B images at 2.8\%.

\subsection{Ablations}
\label{sec:exp_ablations}

\begin{table}[t]
\centering
\small
\setlength{\tabcolsep}{3.1pt}
\begin{tabular}{l cccc c}
\toprule
\textbf{Variant} & \textbf{33.3} & \textbf{11.1} & \textbf{5.6} & \textbf{2.8} & \textbf{Mean} \\
\midrule
\textbf{HyperPrune (full)} & 99.13 & 95.86 & 92.21 & 86.93 & 93.53 \\
\midrule
w/o $\mathcal{L}_{\text{dist}}$ & 98.05 & 87.08 & 82.09 & 75.89 & 85.78 \\
w/o $\mathcal{L}_{\text{con}}$ & 98.40 & 93.96 & 89.14 & 80.29 & 90.45 \\
\midrule
w/o angle ($\beta = 0$) & 98.60 & 94.44 & 89.45 & 81.69 & 91.04 \\
w/o diversity ($\gamma = 0$) & 99.05 & 95.65 & 92.26 & 86.91 & 93.47 \\
\midrule
w/o cross-attention & 97.30 & 89.86 & 83.44 & 76.75 & 86.83 \\
Self-attn.\ text pooling & 98.77 & 94.67 & 90.62 & 84.98 & 92.26 \\
\bottomrule
\end{tabular}
\caption{\textbf{Ablations on Qwen2.5-VL-7B.} One change to the final recipe per row; Rel.\ Acc.\ (\%), mean of 3 seeds, at retention ratios (\%); Mean: over the four ratios shown.}
\label{tab:ablation_model}
\end{table}

\paragraph{Losses and score.} \Cref{tab:ablation_model} shows that self-distillation is essential. Without $\mathcal{L}_{\text{dist}}$, the radius can no longer signal LLM reliance ($-7.8$ points on average, $-11.0$ at 2.8\%). The angle only refines the radius, as relevance alone keeps tokens the LLM barely attends to (\cref{fig:teaser}a). Without $\mathcal{L}_{\text{con}}$, the angle is not aligned with the query. The drop grows from 0.7 at 33.3\% to 6.6 at 2.8\%, and without the angle in the score it is 2.5 on average and 5.2 at 2.8\% (\cref{sec:exp_analysis}).

\paragraph{Architecture design.} Conditioning on the question is essential: without cross-attention, the visual tokens do not attend to the question, and Rel.\ Acc.\ drops by 6.7 points on average and 10.2 at 2.8\%. Replacing the mean-pooled text anchor with a self-attention text encoder does not help: it costs 1.3 points on average and 2.0 at 2.8\%.

\subsection{What Do the Radius and the Angle Encode?}
\label{sec:exp_analysis}

\paragraph{The radius follows what the LLM needs.} On LLaVA-1.5-7B and 13B, deleting the top-11.1\% tokens by radius before the LLM costs 19.9 and 21.0 TextVQA points, against 2.0 and 3.7 for as many random tokens. The radius also ranks tokens like the LLM's own attention: at 2.8\%, its top tokens contain 47\% and 46\% of the top tokens of the unpruned LLM's answer-time attention, 18$\times$ chance. It depends on the question about as little as the LLM's own attention: for two questions about the same image with different answers, 44\% and 60\% of the tokens it keeps are the same, against 46\% and 57\% for the LLM's attention and 2\% at random (\cref{fig:teaser}a shows an example on Qwen2.5-VL-7B).

\begin{figure}[t]
\centering
\input{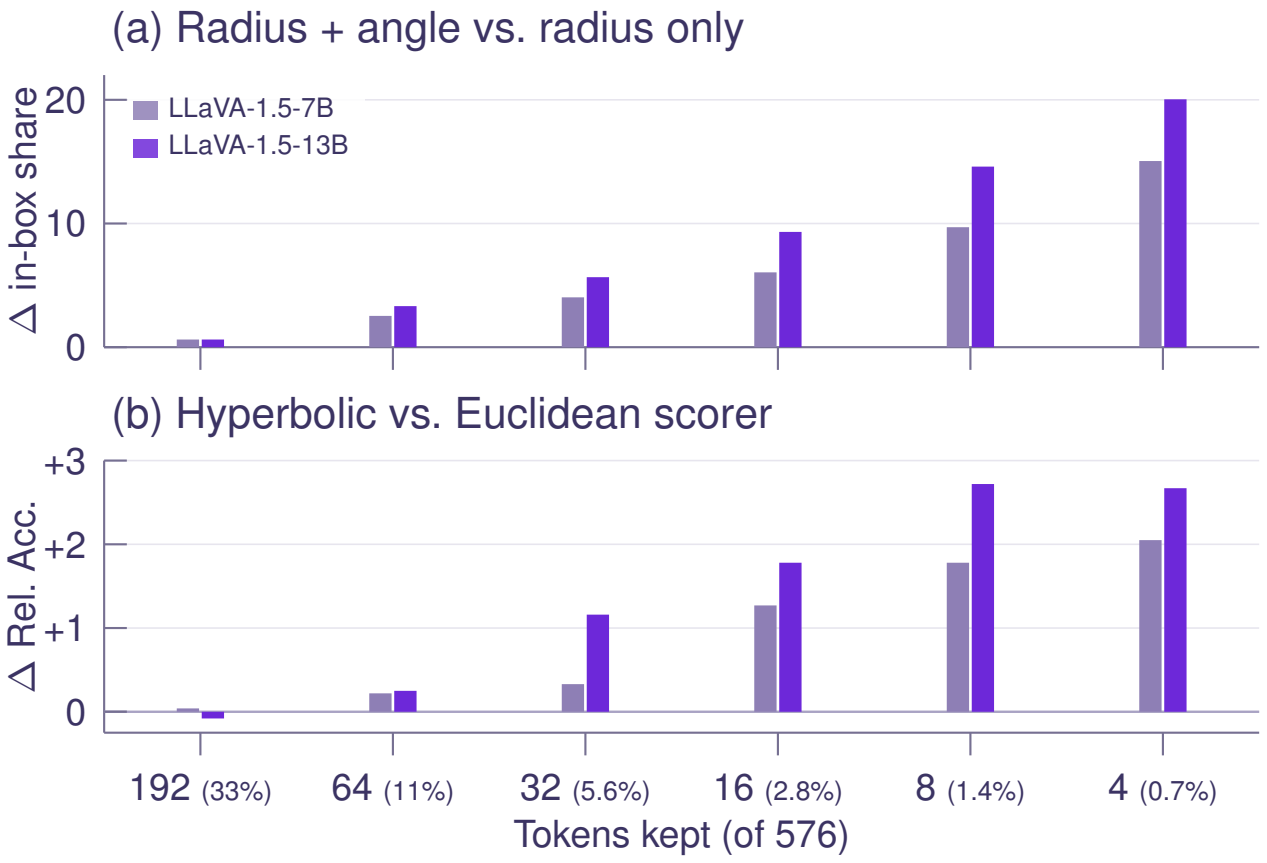}
\caption{\textbf{Effect of the angle and of the geometry as the budget shrinks.} (a) Share of kept tokens inside the asked object's box, radius + angle minus radius only, on GQA question pairs with disjoint boxes. (b) Rel.\ Acc.\ of HyperPrune minus that of the Euclidean scorer. Mean of 3 seeds.}
\label{fig:analysis}
\end{figure}

\paragraph{The angle moves the kept tokens onto the asked object.} On pairs of questions whose answer boxes do not overlap, at 2.8\%, adding the angle raises the share of kept tokens inside the asked box from 32\% to 38\% on LLaVA-1.5-7B and from 23\% to 32\% on LLaVA-1.5-13B, while the share inside the other question's box barely moves (+1 and +2 points): the angle follows the question, not the salient regions of the image. This gain grows as the budget shrinks, to 15 and 20 points at 4 tokens (\cref{fig:analysis}a).

\paragraph{Why hyperbolic space?} We compare HyperPrune with a Euclidean scorer with the same architecture, losses, score and diversity term, which reads the norm of a token as its radius and its cosine similarity to the anchor as its angle, with its own temperature, learning rate and $\beta$ tuned on the development sets of LLaVA-1.5-7B. On LLaVA-1.5-7B and 13B, deleting the top-11.1\% tokens by angle costs HyperPrune 1.3 and 1.7 TextVQA points, no more than deleting random ones, and these tokens share 0.6\% and 0.02\% with the top tokens by radius, below the 11.1\% of chance. In the Euclidean scorer, deleting by angle costs 14.8 and 19.6 points, almost as much as deleting by radius (19.8 and 22.6; \cref{fig:teaser}c for LLaVA-1.5-7B), and the two rankings share 35.4\% and 37.9\% of their tokens. The curvature controls this separation, as \cref{eq:decoupling} predicts. Retrained with $c \le 0.03$, the overlap rises up to 14.0\% and 15.0\% and deleting by angle costs up to 8.5 and 8.1 points, moving towards the Euclidean scorer. In accuracy, the two geometries are level at 192 tokens, and the Euclidean scorer falls further behind as the budget shrinks: the gap grows to 0.22 and 0.25 points at 64 tokens, 1.27 and 1.78 at 16 and 2.05 and 2.67 at 4, and from 16 tokens down it is positive for every seed (\cref{fig:analysis}b).

\section{Conclusion}
\label{sec:conclusion}
At extreme budgets, each kept visual token must be one the LLM relies on and one the question asks about. HyperPrune scores the two with separate signals, the radius and the angle of a learned hyperbolic embedding, and unlike in a Euclidean embedding, the trained angle refines the radius instead of repeating it. HyperPrune sets a new state of the art at extreme budgets on three MLLMs of different capacity and families, transfers zero-shot to video and lowers the time to first token by up to 2.7$\times$. Its limitations are mainly that, unlike training-free methods, it needs one training run per backbone, with answer-grounding boxes and, above all, the teacher's attention maps from the full MLLM, which the features to be released upon publication cover only for these three backbones.

\bibliographystyle{IEEEtranN}
\bibliography{main}

\clearpage
\appendices
\crefalias{section}{appendix}
\section{Additive Form of the Geodesic Distance}
\label{app:sec_decoupling}

Let a visual token $\tilde{v}$ and a question anchor $\tilde{t}$ lie at radii $r(\tilde{v})$ and $r(\tilde{t})$ from the origin $\mathbf{o}$, at an angle $\phi = \phi(\tilde{v}, \tilde{t})$ (\cref{eq:angle}). We work with the rescaled lengths $a = \sqrt{c}\, r(\tilde{v})$, $b = \sqrt{c}\, r(\tilde{t})$ and $\delta = \sqrt{c}\, d_{\mathbb{L}}(\tilde{v}, \tilde{t})$.

\begin{center}
\begin{tikzpicture}
  \fill[hpvHalo] (0,0) circle (1.5);
  \draw[hpvRing, line width=0.5pt] (0,0) circle (1.5);
  \draw[hpvInk!65, densely dashed, line width=0.7pt] (0,0) -- (-1.169,0.674);
  \draw[hpvInk!65, densely dashed, line width=0.7pt] (0,0) -- (0.983,0.689);
  \draw[hpvInk, line width=0.5pt] (35:0.22) arc[start angle=35, end angle=150, radius=0.22];
  \node[font=\scriptsize, text=hpvInk] at (60:0.36) {$\phi$};
  \draw[hpvCentre, line width=1.2pt] (-1.169,0.674) arc[start angle=-116.23, end angle=-63.07, radius=2.405];
  \fill[hpvBorder] (0,0) circle (1.3pt);
  \fill[hpNavy] (-1.169,0.674) circle (2pt);
  \fill[hpvCentre] (0.983,0.689) circle (2pt);
  \node[font=\scriptsize, below=1pt, text=hpvBorder] at (0,0) {$\mathbf{o}$};
  \node[font=\footnotesize, text=hpNavy] at (-1.33,0.82) {$\tilde{t}$};
  \node[font=\footnotesize, text=hpvCentre] at (1.15,0.83) {$\tilde{v}$};
  \node[font=\scriptsize, text=hpvInk] at (-0.66,0.18) {$b$};
  \node[font=\scriptsize, text=hpvInk] at (0.58,0.17) {$a$};
  \node[font=\footnotesize, text=hpvCentre] at (-0.09,0.62) {$\delta$};
  \node[anchor=west, align=left, font=\footnotesize, text=hpvInk, text width=4.8cm, inner sep=0pt] at (1.75,0) {%
    Dashed: the path through $\mathbf{o}$, of length $a + b$.\\[2pt]
    Solid: the geodesic, shorter by $-2\log\sin(\phi/2) \ge 0$. The saving depends only on $\phi$ and vanishes at $\phi = \pi$, where the geodesic passes through $\mathbf{o}$.};
\end{tikzpicture}
\end{center}

\paragraph{1. Law of cosines.}
Since $r(\tilde{v}) = d_{\mathbb{L}}(\tilde{v}, \mathbf{o}) = c^{-1/2} \operatorname{arcosh}(\sqrt{c}\, \tilde{v}_0)$, the first coordinate of $\tilde{v}$ is $\tilde{v}_0 = c^{-1/2} \cosh a$, and the constraint $\langle \tilde{v}, \tilde{v} \rangle_{\mathbb{L}} = -1/c$ gives $\|\tilde{v}_{\text{space}}\|_2 = c^{-1/2} \sinh a$; likewise for $\tilde{t}$ with $b$. By \cref{eq:angle}, $\langle \tilde{v}_{\text{space}}, \tilde{t}_{\text{space}} \rangle = c^{-1} \sinh a \sinh b \cos\phi$, so $\cosh\delta = -c \langle \tilde{v}, \tilde{t} \rangle_{\mathbb{L}}$ becomes
\begin{equation}
    \cosh \delta = \cosh a \cosh b - \sinh a \sinh b \cos\phi .
\end{equation}

\paragraph{2. Exact split by the half angle.}
Writing $1 = \sin^2\tfrac{\phi}{2} + \cos^2\tfrac{\phi}{2}$ and $\cos\phi = \cos^2\tfrac{\phi}{2} - \sin^2\tfrac{\phi}{2}$, and using $\cosh(a \pm b) = \cosh a \cosh b \pm \sinh a \sinh b$,
\begin{align*}
    \cosh \delta
    &= (\cosh a \cosh b + \sinh a \sinh b) \sin^2\tfrac{\phi}{2} \\
    &\quad + (\cosh a \cosh b - \sinh a \sinh b) \cos^2\tfrac{\phi}{2} \\
    &= \cosh(a{+}b) \sin^2\tfrac{\phi}{2} + \cosh(a{-}b) \cos^2\tfrac{\phi}{2} \\
    &= \cosh(a{+}b) \sin^2\tfrac{\phi}{2}\, (1 + \eta),
\end{align*}
where $\eta = \tfrac{\cosh(a-b)}{\cosh(a+b)} \cot^2\tfrac{\phi}{2} \le (e^{-2a} + e^{-2b}) \cot^2\tfrac{\phi}{2}$. No approximation has been made so far.

\paragraph{3. Far from the origin.}
Writing $\cosh x = \tfrac{1}{2} e^{x} (1 + e^{-2x})$ on both sides and taking logarithms gives
\begin{equation*}
    \delta = a + b + 2 \log \sin\tfrac{\phi}{2} + \log(1 + \eta) + \varepsilon ,
\end{equation*}
with $\varepsilon = \log\frac{1 + e^{-2(a+b)}}{1 + e^{-2\delta}} \in [-e^{-2\delta}, 0]$, since $\delta \le a + b$. The additive form therefore holds when $\eta \ll 1$ and $\delta \gg 1$. By the bound on $\eta$, this requires $a, b \gg 1$ and an angle away from $0$, precisely $\tan(\phi/2) \gg e^{-\min(a,b)}$; together these also give $\delta \gg 1$. Dropping $\log(1+\eta)$ and $\varepsilon$ and dividing by $\sqrt{c}$ gives \cref{eq:decoupling}. As $\phi \to 0$, instead, $\eta$ diverges, the $\cosh(a{-}b)$ term dominates and $\delta \to |a - b|$, the distance along a shared ray.

\paragraph{4. Regime of the trained embeddings.}
On 300 held-out GQA development questions and the three training seeds of each backbone, we measure the rescaled radii of the question anchors and of all visual tokens, and the median and maximum relative error of the additive form with respect to the exact $d_{\mathbb{L}}$:
\begin{center}
\footnotesize
\setlength{\tabcolsep}{4pt}
\begin{tabular}{lccccc}
\toprule
& & & & \multicolumn{2}{c}{Rel.\ error (\%)} \\
\cmidrule(l){5-6}
Backbone & $c$ & $b = \sqrt{c}\, r(\tilde{t})$ & $a = \sqrt{c}\, r(\tilde{v})$ & Med. & Max. \\
\midrule
LLaVA-1.5-7B  & 3   & $\approx 8.7$ & $\ge 6.4$ & $<$0.001 & 0.004 \\
LLaVA-1.5-13B & 1.5 & $\approx 6.1$ & $\ge 3.7$ & 0.02 & 0.4 \\
Qwen2.5-VL-7B & 1.5 & $\approx 6.1$ & $\ge 3.7$ & 0.03 & 1.2 \\
\bottomrule
\end{tabular}
\end{center}

On all three backbones the rescaled radii lie well above $1$, and the additive form stays within $1.2\%$ of the exact $d_{\mathbb{L}}$ on every token. Within each image, both distances order the tokens almost identically. \Cref{eq:decoupling} thus holds on the trained embeddings, not only in the asymptotic limit.

\section{Target Teacher Maps for Self-Distillation}
\label{app:sec_gae}

HyperPrune reads the reliance of each visual token from its radius in the hyperbolic embedding (\cref{eq:uncertainty}), which encodes how much the LLM depends on that token to answer the question. Because reliance is not annotated, we obtain it from the unpruned MLLM itself via self-distillation. For each training question, the teacher answers from the full image, and we trace that answer back to the visual tokens it relied on. This yields a distribution over the visual tokens of the image, the target $q_{\text{MLLM}}$, which both branches of the scorer learn to reproduce through $\mathcal{L}_{\text{dist}}$ (\cref{eq:loss_dist}). The question branch, the only one run at inference, thus learns to predict from the visual tokens and the question alone which tokens the full model would rely on, without the teacher or the answer.
Following Lei~\etal~\cite{lei2026TaskRelated}, the trace uses the gradient-weighted attention explanations (GAE) of Chefer~\etal~\cite{chefer2021generic}, computed once per training sample offline and cached with the vision features.

\paragraph{Answer generation.}
The teacher answers the training question greedily from the full image, producing a token sequence $y_{1:T}$ with $T \le 24$. A second forward pass over the prompt and the generated answer records the attention maps $A^l \in \mathbb{R}^{N_h \times N_s \times N_s}$ of every layer $l = 1, \dots, L$, where $N_s$ is the sequence length and $N_h$ the number of heads.

\paragraph{Gradient-weighted attention.}
For each answer token $y_t$, let $z_t$ be its logit at the position $k_t$ that predicts it. The attention map $A^{l,h}$ of each head $h$ is weighted by its gradient with respect to $z_t$, only positive contributions are kept, and the result is averaged over the $N_h$ heads:
\begin{equation} \label{eq:gae_layer}
    G^l_t = \frac{1}{N_h} \sum_{h=1}^{N_h} \left(A^{l,h} \odot \frac{\partial z_t}{\partial A^{l,h}}\right)^{+} \in \mathbb{R}^{N_s \times N_s}.
\end{equation}

\paragraph{Propagation across layers.}
In layer $l$, each position $i$ updates its representation by attending to itself and to the earlier positions $j \le i$. To credit visual tokens for both direct and multi-hop attention chains, we follow~\cite{chefer2021generic} and trace the attribution backward from the output, starting from the one-hot row vector $\mathbf{a}_t = \mathbf{e}_{k_t}^\top \in \mathbb{R}^{1 \times N_s}$ at $k_t$:
\begin{equation} \label{eq:gae_rollout}
    \mathbf{a}_t \leftarrow \mathbf{a}_t + \mathbf{a}_t G^l_t, \qquad l = L, \dots, 1.
\end{equation}
At the input, entry $j$ of $\mathbf{a}_t$ sums the attribution over all paths from position $j$ to $k_t$, corresponding to row $k_t$ of the relevance matrix $(I + G^L_t) \cdots (I + G^1_t)$ of~\cite{chefer2021generic}. The attribution of visual token $i$ is the entry of $\mathbf{a}_t$ at its sequence position $\pi(i)$, averaged over the answer: $R_i = \frac{1}{T}\sum_{t=1}^{T} a_{t, \pi(i)}$.

\paragraph{Target distribution.}
To remove the long tail of low attribution, we keep the half of the visual tokens with the highest attribution $R_i$, set the others to zero, and normalise them to sum to one, yielding $q_{\text{MLLM}}$. On LLaVA-1.5, whose images are padded to a square, $q_{\text{MLLM}}$ is set to zero on tokens that lie entirely on the padding and rescaled to sum to one.

\section{Full State-of-the-Art Tables and Efficiency}
\label{app:sec_sota_full}

\begin{figure}[!ht]
\centering
\begin{tikzpicture}
\begin{axis}[hp pareto, height=2.4cm, xmin=140, xmax=250, ymin=60, ymax=101.5, xtick={160,180,200,220,240}, ytick={60,70,80,90,100}, legend pos=south east]
  \addplot[hp ref, forget plot] coordinates {(155,100) (250,100)};
  \addplot[hp fastv] table[row sep=\\] {x y\\ 158.4 66.91\\ 158.6 81.65\\ 166.7 92.83\\ 172.1 96.51\\};
  \addlegendentry{FastV}
  \addplot[hp divprune] table[row sep=\\] {x y\\ 154.6 68.05\\ 156.0 80.38\\ 157.8 90.13\\ 167.7 95.15\\ 176.0 96.99\\};
  \addlegendentry{DivPrune}
  \addplot[hp holov] table[row sep=\\] {x y\\ 154.7 67.89\\ 155.3 76.29\\ 155.6 84.05\\ 167.3 91.17\\ 173.8 94.81\\};
  \addlegendentry{HoloV}
  \addplot[hp vlmpruner] table[row sep=\\] {x y\\ 158.4 75.51\\ 161.1 85.30\\ 164.5 92.19\\ 177.6 96.76\\ 187.0 98.01\\};
  \addlegendentry{VLM-Pruner}
  \addplot[hp prunesid] table[row sep=\\] {x y\\ 163.2 78.71\\ 168.2 81.69\\ 167.1 87.39\\ 178.5 93.07\\ 187.0 95.33\\};
  \addlegendentry{PruneSID}
  \addplot[hp taskrel] table[row sep=\\] {x y\\ 154.7 64.89\\ 154.3 76.82\\ 155.0 85.31\\ 167.0 92.56\\ 176.3 95.42\\};
  \addlegendentry{Task-Related}
  \addplot[hp ours] table[row sep=\\] {x y\\ 155.6 86.93\\ 157.8 92.21\\ 158.2 95.86\\ 167.2 98.15\\ 174.4 99.13\\};
  \addlegendentry{\textbf{HyperPrune}}
  \addplot[hp dense] coordinates {(236.3,100)};
  \addlegendentry{Unpruned}
  \node[hp budget, anchor=east]       at (axis cs:155.6,86.93) {\hpbudget{2.8\%}};
  \node[hp budget, anchor=east]       at (axis cs:157.8,92.21) {\hpbudget{5.6\%}};
  \node[hp budget, anchor=east]       at (axis cs:158.2,95.86) {\hpbudget{11.1\%}};
  \node[hp budget, anchor=south east] at (axis cs:167.2,98.15) {\hpbudget{22.2\%}};
  \node[hp budget, anchor=south west] at (axis cs:174.4,99.13) {\hpbudget{33.3\%}};
\end{axis}
\end{tikzpicture}
\caption{\textbf{Accuracy vs.\ time to first token on Qwen2.5-VL-7B.} Each line joins the retention ratios of one method (33.3, 22.2, 11.1, 5.6 and 2.8\%); Rel.\ Acc.\ from \cref{tab:sota_qwen_full}; the 2.8\% point of FastV, 51.5\%, is below the axis.}
\label{fig:pareto_qwen}
\end{figure}
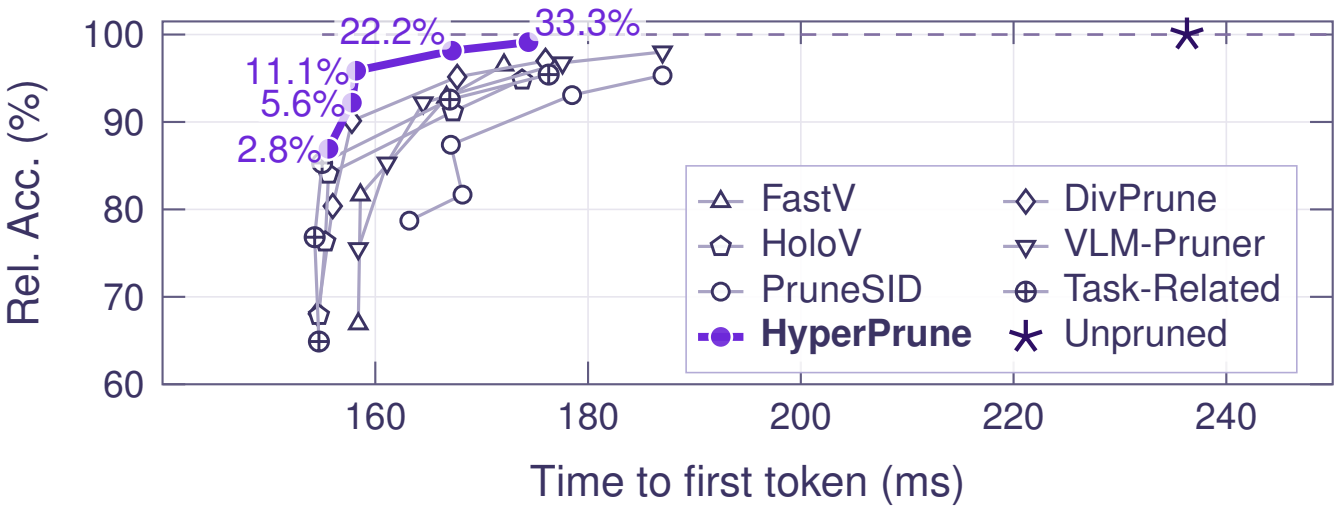

\Cref{tab:sota_llava,tab:sota_llava13b} report every benchmark at all five budgets on LLaVA-1.5-7B and LLaVA-1.5-13B (summarised at extreme budgets in \cref{tab:sota_llava_extreme}). \Cref{tab:sota_qwen_full} is the full Qwen2.5-VL-7B table with all five retention ratios (main text: \cref{tab:sota_qwen}, without 33.3\% and 22.2\%). \Cref{fig:pareto_qwen} shows the accuracy--latency front of Qwen2.5-VL-7B (main text: LLaVA-1.5-7B, \cref{fig:pareto_efficiency}).

\paragraph{Zero-shot video protocol.}
The video results (\cref{tab:video_transfer}) use 32 uniformly sampled frames per video with at most 200{,}704 pixels per frame, giving at most 4{,}096 visual tokens per video because Qwen2.5-VL merges consecutive frame pairs. Subtitles are not used. Every method sees the same frames, keeps a single global budget over all of them, and reuses its Qwen2.5-VL image settings at the same ratio without video tuning. VLM-Pruner receives the frames stacked into one image, while HoloV and PruneSID are omitted because their official code does not support video inputs.

\paragraph{Latency protocol.}
The TTFT of \cref{fig:pareto_efficiency,fig:pareto_qwen} is measured on one NVIDIA RTX 3090 with batch size 1 on 300 requests per backbone (50 drawn at random from each of the six image benchmarks, after 6 warm-up requests), using the precision of the accuracy rows (LLaVA-1.5 in fp16 with the CLIP tower in fp32; Qwen2.5-VL in bf16). TTFT covers the vision tower, token selection, and LLM prefill; we report the median over requests and over three repetitions.

\begin{table*}[t]
\centering
\footnotesize
\setlength{\tabcolsep}{3.2pt}
\begin{tabular}{ll c cccccc c}
\toprule
\textbf{Budget} & \textbf{Method} & \textbf{Training-Free} & \textbf{GQA} & \textbf{TextVQA} & \textbf{POPE} & \textbf{MME} & \textbf{SQA-IMG} & \textbf{MMB-EN} & \textbf{Rel.\ Acc.\ (\%)} \\
\midrule
576 tokens & Unpruned & -- & 61.92 & 58.23 & 85.99 & 1517.8 & 69.46 & 64.18 & 100.00 \\
\midrule
\multicolumn{10}{l}{\textbf{Budget: 192 tokens} (33.3\% retained)} \\
& FastV~\cite{chen2024fastv} {\scriptsize (ECCV '24)} & Yes & 58.59 & 56.81 & 79.77 & \underline{1472.2} & 68.77 & \underline{63.75} & 96.71 \\
& DivPrune~\cite{alvar2025divprune} {\scriptsize (CVPR '25)} & Yes & 60.12 & 56.98 & 86.89 & 1430.7 & 68.67 & 62.97 & 97.87 \\
& HoloV~\cite{zou2026don} {\scriptsize (NeurIPS '25)} & Yes & 58.61 & 55.97 & 85.16 & 1436.7 & 67.28 & 62.80 & 96.53 \\
& CDPruner~\cite{zhang2026CDPruner} {\scriptsize (NeurIPS '25)} & Yes & 60.30 & 57.15 & \textbf{87.15} & 1441.2 & 68.72 & \textbf{63.83} & 98.37 \\
& VLM-Pruner~\cite{Wu_2026_CVPR} {\scriptsize (CVPR '26)} & Yes & \textbf{61.29} & \textbf{57.97} & 85.70 & \textbf{1473.0} & \textbf{69.56} & 62.80 & \textbf{98.88} \\
& PruneSID~\cite{fang2026pruneSID} {\scriptsize (ICLR '26)} & Yes & 59.07 & 55.09 & 86.16 & 1418.9 & 68.42 & 62.37 & 96.56 \\
& Task-Related~\cite{lei2026TaskRelated} {\scriptsize (ICLR '26)} & No & 58.79 & 57.28 & 84.05 & 1445.0 & \underline{68.82} & 62.71 & 97.18\stdv{0.12} \\
\cmidrule(lr){2-10}
& \textbf{HyperPrune} & No & \underline{60.56} & \underline{57.55} & \underline{87.06} & 1457.2 & 68.70 & 63.63 & \underline{98.66}\stdv{0.09} \\
\midrule
\multicolumn{10}{l}{\textbf{Budget: 128 tokens} (22.2\% retained)} \\
& FastV~\cite{chen2024fastv} {\scriptsize (ECCV '24)} & Yes & 56.97 & 56.09 & 76.09 & \underline{1456.0} & 68.91 & \underline{62.71} & 94.95 \\
& DivPrune~\cite{alvar2025divprune} {\scriptsize (CVPR '25)} & Yes & 59.29 & 56.07 & 86.69 & 1381.1 & 68.52 & 62.29 & 96.59 \\
& HoloV~\cite{zou2026don} {\scriptsize (NeurIPS '25)} & Yes & 57.61 & 55.59 & 82.04 & 1423.6 & \underline{69.11} & 61.94 & 95.62 \\
& CDPruner~\cite{zhang2026CDPruner} {\scriptsize (NeurIPS '25)} & Yes & 59.88 & 56.32 & \textbf{87.37} & 1437.7 & 68.62 & 62.37 & 97.62 \\
& VLM-Pruner~\cite{Wu_2026_CVPR} {\scriptsize (CVPR '26)} & Yes & \textbf{60.76} & \textbf{57.29} & 85.10 & \textbf{1464.5} & \textbf{69.51} & 62.37 & \textbf{98.21} \\
& PruneSID~\cite{fang2026pruneSID} {\scriptsize (ICLR '26)} & Yes & 58.10 & 54.36 & 84.66 & 1424.7 & 68.42 & 62.20 & 95.82 \\
& Task-Related~\cite{lei2026TaskRelated} {\scriptsize (ICLR '26)} & No & 57.10 & 56.15 & 81.75 & 1402.5 & 69.06 & 61.45 & 95.22\stdv{0.11} \\
\cmidrule(lr){2-10}
& \textbf{HyperPrune} & No & \underline{60.26} & \underline{56.98} & \underline{86.78} & 1436.5 & 68.52 & \textbf{63.57} & \underline{98.07}\stdv{0.20} \\
\midrule
\multicolumn{10}{l}{\textbf{Budget: 64 tokens} (11.1\% retained)} \\
& FastV~\cite{chen2024fastv} {\scriptsize (ECCV '24)} & Yes & 53.56 & 53.88 & 67.89 & 1360.5 & \textbf{69.51} & 59.62 & 90.10 \\
& DivPrune~\cite{alvar2025divprune} {\scriptsize (CVPR '25)} & Yes & 57.51 & 54.85 & 85.71 & 1348.0 & 68.02 & 59.79 & 94.44 \\
& HoloV~\cite{zou2026don} {\scriptsize (NeurIPS '25)} & Yes & 55.04 & 55.00 & 76.96 & 1372.7 & 68.77 & 60.22 & 92.69 \\
& CDPruner~\cite{zhang2026CDPruner} {\scriptsize (NeurIPS '25)} & Yes & 58.64 & 54.95 & \textbf{87.41} & \underline{1419.1} & 68.42 & \underline{61.51} & \underline{96.43} \\
& VLM-Pruner~\cite{Wu_2026_CVPR} {\scriptsize (CVPR '26)} & Yes & \underline{59.39} & \underline{55.86} & 81.76 & 1415.0 & 68.77 & 60.65 & 95.61 \\
& PruneSID~\cite{fang2026pruneSID} {\scriptsize (ICLR '26)} & Yes & 57.52 & 54.12 & 84.51 & 1382.4 & 68.67 & 59.62 & 94.49 \\
& Task-Related~\cite{lei2026TaskRelated} {\scriptsize (ICLR '26)} & No & 55.09 & 54.71 & 76.20 & 1348.2 & \underline{69.36} & 60.40 & 92.39\stdv{0.20} \\
\cmidrule(lr){2-10}
& \textbf{HyperPrune} & No & \textbf{59.50} & \textbf{56.46} & \underline{86.69} & \textbf{1419.5} & 68.86 & \textbf{62.29} & \textbf{97.27}\stdv{0.17} \\
\midrule
\multicolumn{10}{l}{\textbf{Budget: 32 tokens} (5.6\% retained)} \\
& FastV~\cite{chen2024fastv} {\scriptsize (ECCV '24)} & Yes & 49.71 & 50.75 & 54.77 & 1105.1 & \underline{69.31} & 54.30 & 81.39 \\
& DivPrune~\cite{alvar2025divprune} {\scriptsize (CVPR '25)} & Yes & 54.75 & 52.89 & 80.96 & 1284.9 & 68.32 & 58.68 & 91.31 \\
& HoloV~\cite{zou2026don} {\scriptsize (NeurIPS '25)} & Yes & 52.28 & \underline{53.39} & 70.55 & 1285.8 & 68.67 & 58.59 & 88.84 \\
& CDPruner~\cite{zhang2026CDPruner} {\scriptsize (NeurIPS '25)} & Yes & \underline{57.16} & 53.23 & \textbf{87.81} & \underline{1352.8} & 69.21 & \underline{60.05} & \underline{94.70} \\
& VLM-Pruner~\cite{Wu_2026_CVPR} {\scriptsize (CVPR '26)} & Yes & 55.53 & 53.12 & 72.81 & 1319.5 & \textbf{69.91} & 57.90 & 90.56 \\
& PruneSID~\cite{fang2026pruneSID} {\scriptsize (ICLR '26)} & Yes & 54.57 & 51.93 & 79.45 & 1303.7 & 68.22 & 56.53 & 90.32 \\
& Task-Related~\cite{lei2026TaskRelated} {\scriptsize (ICLR '26)} & No & 52.30 & 52.80 & 68.56 & 1240.2 & 68.75 & 58.65 & 87.83\stdv{0.67} \\
\cmidrule(lr){2-10}
& \textbf{HyperPrune} & No & \textbf{58.64} & \textbf{55.09} & \underline{86.74} & \textbf{1387.1} & 68.65 & \textbf{60.31} & \textbf{95.73}\stdv{0.11} \\
\midrule
\multicolumn{10}{l}{\textbf{Budget: 16 tokens} (2.8\% retained)} \\
& FastV~\cite{chen2024fastv} {\scriptsize (ECCV '24)} & Yes & 44.11 & 47.91 & 33.14 & 901.5 & \textbf{69.96} & 41.32 & 69.43 \\
& DivPrune~\cite{alvar2025divprune} {\scriptsize (CVPR '25)} & Yes & 51.44 & 49.90 & 70.05 & 1217.8 & 69.11 & 52.41 & 85.27 \\
& HoloV~\cite{zou2026don} {\scriptsize (NeurIPS '25)} & Yes & 48.48 & 50.64 & 59.54 & 1160.8 & 67.67 & 53.69 & 82.01 \\
& CDPruner~\cite{zhang2026CDPruner} {\scriptsize (NeurIPS '25)} & Yes & \underline{55.28} & \underline{50.87} & \textbf{86.92} & \underline{1312.6} & 68.42 & \underline{57.47} & \underline{92.04} \\
& VLM-Pruner~\cite{Wu_2026_CVPR} {\scriptsize (CVPR '26)} & Yes & 49.05 & 47.48 & 54.16 & 1080.2 & 68.02 & 49.23 & 78.26 \\
& PruneSID~\cite{fang2026pruneSID} {\scriptsize (ICLR '26)} & Yes & 50.87 & 50.49 & 70.96 & 1201.4 & 67.97 & 52.23 & 84.96 \\
& Task-Related~\cite{lei2026TaskRelated} {\scriptsize (ICLR '26)} & No & 48.23 & 49.09 & 55.05 & 1146.6 & 68.27 & 50.17 & 79.70\stdv{1.43} \\
\cmidrule(lr){2-10}
& \textbf{HyperPrune} & No & \textbf{57.10} & \textbf{52.72} & \underline{86.29} & \textbf{1366.1} & \underline{69.38} & \textbf{58.76} & \textbf{94.09}\stdv{0.34} \\
\bottomrule
\end{tabular}
\caption{\textbf{State-of-the-art comparison on LLaVA-1.5-7B across visual token budgets.} Performance on six standard vision-language benchmarks: GQA, TextVQA, POPE (F1), MME-Perception, ScienceQA-IMG, and MMBench-EN. Rel.\ Acc.\ is the mean, over the six benchmarks, of each score relative to the unpruned backbone. Row groups correspond to target visual token budgets (192, 128, 64, 32, 16 out of 576 tokens). All methods are evaluated in the same harness on the same GPU model. At 32 and 16 tokens, budget-dependent settings of the baselines are tuned on the same held-out development set as HyperPrune. HyperPrune and Task-Related report the mean over 3 training seeds; $\pm$ is the seed standard deviation of their Rel.\ Acc. \textbf{Bold} indicates best result; \underline{underline} indicates second best.}
\label{tab:sota_llava}
\end{table*}

\begin{table*}[t]
\centering
\footnotesize
\setlength{\tabcolsep}{3.2pt}
\begin{tabular}{ll c cccccc c}
\toprule
\textbf{Budget} & \textbf{Method} & \textbf{Training-Free} & \textbf{GQA} & \textbf{TextVQA} & \textbf{POPE} & \textbf{MME} & \textbf{SQA-IMG} & \textbf{MMB-EN} & \textbf{Rel.\ Acc.\ (\%)} \\
\midrule
576 tokens & Unpruned & -- & 63.29 & 61.13 & 86.02 & 1529.5 & 72.68 & 68.81 & 100.00 \\
\midrule
\multicolumn{10}{l}{\textbf{Budget: 192 tokens} (33.3\% retained)} \\
& FastV~\cite{chen2024fastv} {\scriptsize (ECCV '24)} & Yes & \underline{61.13} & \underline{60.19} & 82.96 & \underline{1516.3} & \textbf{73.77} & \textbf{67.61} & \underline{98.40} \\
& DivPrune~\cite{alvar2025divprune} {\scriptsize (CVPR '25)} & Yes & 59.97 & 58.52 & \textbf{86.77} & 1484.3 & 72.73 & 66.92 & 97.62 \\
& HoloV~\cite{zou2026don} {\scriptsize (NeurIPS '25)} & Yes & 58.69 & 57.90 & 84.08 & 1445.7 & 72.04 & 66.49 & 95.91 \\
& CDPruner~\cite{zhang2026CDPruner} {\scriptsize (NeurIPS '25)} & Yes & 60.35 & 58.74 & 86.46 & 1490.1 & 72.38 & 66.67 & 97.64 \\
& VLM-Pruner~\cite{Wu_2026_CVPR} {\scriptsize (CVPR '26)} & Yes & \textbf{62.44} & \textbf{60.44} & \underline{86.56} & \textbf{1530.9} & 72.68 & \underline{67.27} & \textbf{99.33} \\
& PruneSID~\cite{fang2026pruneSID} {\scriptsize (ICLR '26)} & Yes & 59.33 & 56.89 & 85.25 & 1456.3 & 73.08 & 66.32 & 96.34 \\
& Task-Related~\cite{lei2026TaskRelated} {\scriptsize (ICLR '26)} & No & 59.03 & 59.54 & 83.52 & 1485.5 & \underline{73.33} & 67.18 & 97.24\stdv{0.05} \\
\cmidrule(lr){2-10}
& \textbf{HyperPrune} & No & 61.03 & 59.39 & 86.41 & 1488.3 & 73.14 & \textbf{67.61} & 98.37\stdv{0.11} \\
\midrule
\multicolumn{10}{l}{\textbf{Budget: 128 tokens} (22.2\% retained)} \\
& FastV~\cite{chen2024fastv} {\scriptsize (ECCV '24)} & Yes & 59.44 & 58.70 & 79.22 & 1471.5 & \underline{73.72} & 66.75 & 96.11 \\
& DivPrune~\cite{alvar2025divprune} {\scriptsize (CVPR '25)} & Yes & 58.82 & 57.92 & \underline{86.73} & 1467.7 & 72.73 & 66.41 & 96.84 \\
& HoloV~\cite{zou2026don} {\scriptsize (NeurIPS '25)} & Yes & 57.46 & 58.14 & 81.87 & 1421.0 & 73.67 & \textbf{67.18} & 95.50 \\
& CDPruner~\cite{zhang2026CDPruner} {\scriptsize (NeurIPS '25)} & Yes & 59.58 & 58.42 & \textbf{87.29} & 1473.8 & 72.78 & 66.67 & 97.43 \\
& VLM-Pruner~\cite{Wu_2026_CVPR} {\scriptsize (CVPR '26)} & Yes & \textbf{62.15} & \textbf{59.91} & 86.44 & \textbf{1537.5} & 72.48 & 66.92 & \textbf{99.03} \\
& PruneSID~\cite{fang2026pruneSID} {\scriptsize (ICLR '26)} & Yes & 58.56 & 57.64 & 83.80 & 1429.6 & 72.63 & 65.89 & 95.56 \\
& Task-Related~\cite{lei2026TaskRelated} {\scriptsize (ICLR '26)} & No & 57.56 & 59.02 & 80.36 & 1476.5 & \underline{73.72} & 66.81 & 95.99\stdv{0.32} \\
\cmidrule(lr){2-10}
& \textbf{HyperPrune} & No & \underline{60.32} & \underline{59.39} & 86.42 & \underline{1493.4} & \textbf{73.99} & \underline{67.07} & \underline{98.30}\stdv{0.09} \\
\midrule
\multicolumn{10}{l}{\textbf{Budget: 64 tokens} (11.1\% retained)} \\
& FastV~\cite{chen2024fastv} {\scriptsize (ECCV '24)} & Yes & 56.07 & 55.16 & 70.64 & 1376.8 & 71.69 & 63.83 & 90.39 \\
& DivPrune~\cite{alvar2025divprune} {\scriptsize (CVPR '25)} & Yes & 57.77 & 57.09 & 84.54 & 1457.7 & 71.54 & 64.43 & 95.05 \\
& HoloV~\cite{zou2026don} {\scriptsize (NeurIPS '25)} & Yes & 55.67 & 57.31 & 75.54 & 1397.0 & \textbf{74.27} & 65.03 & 92.92 \\
& CDPruner~\cite{zhang2026CDPruner} {\scriptsize (NeurIPS '25)} & Yes & 59.25 & 57.53 & \textbf{86.97} & 1449.9 & 72.53 & \underline{65.64} & 96.47 \\
& VLM-Pruner~\cite{Wu_2026_CVPR} {\scriptsize (CVPR '26)} & Yes & \textbf{61.10} & \textbf{58.76} & 84.47 & \textbf{1510.4} & 72.53 & 64.09 & \underline{97.09} \\
& PruneSID~\cite{fang2026pruneSID} {\scriptsize (ICLR '26)} & Yes & 58.26 & 56.24 & 82.81 & 1481.1 & 72.19 & 63.57 & 94.81 \\
& Task-Related~\cite{lei2026TaskRelated} {\scriptsize (ICLR '26)} & No & 54.76 & 56.83 & 71.80 & 1380.6 & \underline{72.93} & 64.83 & 91.30\stdv{0.19} \\
\cmidrule(lr){2-10}
& \textbf{HyperPrune} & No & \underline{59.91} & \underline{58.59} & \underline{86.19} & \underline{1494.2} & 72.76 & \textbf{65.72} & \textbf{97.33}\stdv{0.16} \\
\midrule
\multicolumn{10}{l}{\textbf{Budget: 32 tokens} (5.6\% retained)} \\
& FastV~\cite{chen2024fastv} {\scriptsize (ECCV '24)} & Yes & 52.04 & 51.68 & 57.95 & 1250.9 & \textbf{73.48} & 57.99 & 83.55 \\
& DivPrune~\cite{alvar2025divprune} {\scriptsize (CVPR '25)} & Yes & 55.86 & 54.60 & 79.59 & 1370.8 & 71.19 & 61.68 & 91.22 \\
& HoloV~\cite{zou2026don} {\scriptsize (NeurIPS '25)} & Yes & 53.30 & 55.32 & 68.95 & 1287.3 & \underline{72.78} & 62.29 & 88.28 \\
& CDPruner~\cite{zhang2026CDPruner} {\scriptsize (NeurIPS '25)} & Yes & \underline{58.27} & 55.26 & \textbf{87.71} & 1415.3 & 72.14 & \underline{64.09} & \underline{94.89} \\
& VLM-Pruner~\cite{Wu_2026_CVPR} {\scriptsize (CVPR '26)} & Yes & 57.74 & \underline{56.52} & 78.17 & \underline{1456.4} & 72.53 & 62.89 & 93.50 \\
& PruneSID~\cite{fang2026pruneSID} {\scriptsize (ICLR '26)} & Yes & 55.53 & 54.56 & 76.47 & 1368.4 & 72.73 & 61.86 & 90.89 \\
& Task-Related~\cite{lei2026TaskRelated} {\scriptsize (ICLR '26)} & No & 50.65 & 53.43 & 61.68 & 1186.5 & 70.39 & 58.45 & 83.08\stdv{0.14} \\
\cmidrule(lr){2-10}
& \textbf{HyperPrune} & No & \textbf{59.41} & \textbf{57.13} & \underline{85.85} & \textbf{1466.7} & 72.72 & \textbf{64.63} & \textbf{96.16}\stdv{0.22} \\
\midrule
\multicolumn{10}{l}{\textbf{Budget: 16 tokens} (2.8\% retained)} \\
& FastV~\cite{chen2024fastv} {\scriptsize (ECCV '24)} & Yes & 46.29 & 47.93 & 38.69 & 1008.0 & 70.75 & 45.53 & 70.99 \\
& DivPrune~\cite{alvar2025divprune} {\scriptsize (CVPR '25)} & Yes & 52.82 & 50.82 & 67.43 & 1261.2 & 69.86 & 58.68 & 84.81 \\
& HoloV~\cite{zou2026don} {\scriptsize (NeurIPS '25)} & Yes & 49.94 & 51.99 & 57.36 & 1169.8 & 70.30 & 58.25 & 81.42 \\
& CDPruner~\cite{zhang2026CDPruner} {\scriptsize (NeurIPS '25)} & Yes & \underline{56.96} & 52.38 & \textbf{85.69} & \underline{1411.9} & 70.65 & \underline{60.65} & \underline{92.16} \\
& VLM-Pruner~\cite{Wu_2026_CVPR} {\scriptsize (CVPR '26)} & Yes & 52.73 & \underline{53.29} & 64.28 & 1232.3 & \textbf{71.89} & 59.36 & 85.16 \\
& PruneSID~\cite{fang2026pruneSID} {\scriptsize (ICLR '26)} & Yes & 51.44 & 52.72 & 66.29 & 1216.5 & 70.50 & 58.33 & 84.31 \\
& Task-Related~\cite{lei2026TaskRelated} {\scriptsize (ICLR '26)} & No & 44.62 & 48.27 & 39.44 & 903.5 & 67.89 & 35.88 & 66.65\stdv{1.38} \\
\cmidrule(lr){2-10}
& \textbf{HyperPrune} & No & \textbf{58.58} & \textbf{54.03} & \underline{83.81} & \textbf{1428.4} & \underline{70.86} & \textbf{62.54} & \textbf{93.36}\stdv{0.33} \\
\bottomrule
\end{tabular}
\caption{\textbf{State-of-the-art comparison on LLaVA-1.5-13B across visual token budgets.} Performance on six standard vision-language benchmarks: GQA, TextVQA, POPE (F1), MME-Perception, ScienceQA-IMG, and MMBench-EN. Rel.\ Acc.\ is the mean, over the six benchmarks, of each score relative to the unpruned backbone. Row groups correspond to target visual token budgets (192, 128, 64, 32, 16 out of 576 tokens). All methods are evaluated in the same harness on the same GPU model. At 32 and 16 tokens, budget-dependent settings of the baselines are tuned on the same held-out development set as HyperPrune. HyperPrune and Task-Related report the mean over 3 training seeds; $\pm$ is the seed standard deviation of their Rel.\ Acc. \textbf{Bold} indicates best result; \underline{underline} indicates second best.}
\label{tab:sota_llava13b}
\end{table*}

\begin{table*}[t]
\centering
\footnotesize
\setlength{\tabcolsep}{3.2pt}
\begin{tabular}{ll c cccccc c}
\toprule
\textbf{Ratio} & \textbf{Method} & \textbf{Training-Free} & \textbf{GQA} & \textbf{TextVQA} & \textbf{POPE} & \textbf{MME} & \textbf{SQA-IMG} & \textbf{MMB-EN} & \textbf{Rel.\ Acc.\ (\%)} \\
\midrule
100\% & Unpruned & -- & 60.73 & 82.81 & 86.77 & 1696.1 & 88.00 & 83.51 & 100.00 \\
\midrule
\multicolumn{10}{l}{\textbf{Retention ratio: 33.3\%} (192 tokens per 576)} \\
& FastV~\cite{chen2024fastv} {\scriptsize (ECCV '24)} & Yes & 56.54 & 81.89 & 83.66 & 1685.2 & \textbf{85.97} & 78.18 & 96.51 \\
& DivPrune~\cite{alvar2025divprune} {\scriptsize (CVPR '25)} & Yes & 59.86 & 79.69 & 85.00 & 1661.2 & 84.18 & 79.81 & 96.99 \\
& HoloV~\cite{zou2026don} {\scriptsize (NeurIPS '25)} & Yes & 58.64 & 72.11 & 83.65 & 1659.4 & 85.42 & 78.44 & 94.81 \\
& VLM-Pruner~\cite{Wu_2026_CVPR} {\scriptsize (CVPR '26)} & Yes & \underline{60.02} & 79.77 & 85.70 & \textbf{1701.7} & \underline{85.72} & \underline{80.50} & \underline{98.01} \\
& PruneSID~\cite{fang2026pruneSID} {\scriptsize (ICLR '26)} & Yes & 58.74 & 73.75 & \underline{86.11} & 1672.9 & 84.53 & 77.06 & 95.33 \\
& Task-Related~\cite{lei2026TaskRelated} {\scriptsize (ICLR '26)} & No & 55.65 & \underline{82.62} & 80.44 & 1683.5 & 83.69 & 78.55 & 95.42\stdv{0.61} \\
\cmidrule(lr){2-10}
& \textbf{HyperPrune} & No & \textbf{60.35} & \textbf{82.97} & \textbf{87.81} & \underline{1695.2} & 85.26 & \textbf{81.16} & \textbf{99.13}\stdv{0.09} \\
\midrule
\multicolumn{10}{l}{\textbf{Retention ratio: 22.2\%} (128 tokens per 576)} \\
& FastV~\cite{chen2024fastv} {\scriptsize (ECCV '24)} & Yes & 53.99 & 80.69 & 80.29 & 1612.6 & 83.59 & 73.54 & 92.83 \\
& DivPrune~\cite{alvar2025divprune} {\scriptsize (CVPR '25)} & Yes & 58.71 & 75.62 & 84.07 & 1638.4 & \underline{84.48} & 78.01 & 95.15 \\
& HoloV~\cite{zou2026don} {\scriptsize (NeurIPS '25)} & Yes & 57.65 & 64.23 & 81.69 & 1626.9 & 82.25 & 76.03 & 91.17 \\
& VLM-Pruner~\cite{Wu_2026_CVPR} {\scriptsize (CVPR '26)} & Yes & \underline{59.41} & 77.85 & 85.30 & \underline{1669.8} & \textbf{85.37} & \underline{79.30} & \underline{96.76} \\
& PruneSID~\cite{fang2026pruneSID} {\scriptsize (ICLR '26)} & Yes & 58.34 & 66.86 & \underline{85.74} & 1630.5 & 83.64 & 76.55 & 93.07 \\
& Task-Related~\cite{lei2026TaskRelated} {\scriptsize (ICLR '26)} & No & 53.14 & \textbf{81.67} & 77.26 & 1599.9 & 82.99 & 76.43 & 92.56\stdv{0.50} \\
\cmidrule(lr){2-10}
& \textbf{HyperPrune} & No & \textbf{60.06} & \underline{81.22} & \textbf{88.20} & \textbf{1690.3} & 83.80 & \textbf{79.64} & \textbf{98.15}\stdv{0.29} \\
\midrule
\multicolumn{10}{l}{\textbf{Retention ratio: 11.1\%} (64 tokens per 576)} \\
& FastV~\cite{chen2024fastv} {\scriptsize (ECCV '24)} & Yes & 47.42 & 71.29 & 70.60 & 1429.7 & 78.48 & 59.19 & 81.65 \\
& DivPrune~\cite{alvar2025divprune} {\scriptsize (CVPR '25)} & Yes & 56.32 & 65.74 & 79.93 & 1584.5 & 82.65 & 74.48 & 90.13 \\
& HoloV~\cite{zou2026don} {\scriptsize (NeurIPS '25)} & Yes & 54.23 & 49.26 & 77.50 & 1513.3 & 79.42 & 72.42 & 84.05 \\
& VLM-Pruner~\cite{Wu_2026_CVPR} {\scriptsize (CVPR '26)} & Yes & \underline{57.10} & 69.86 & \underline{82.09} & \underline{1621.5} & \textbf{83.74} & \underline{74.66} & \underline{92.19} \\
& PruneSID~\cite{fang2026pruneSID} {\scriptsize (ICLR '26)} & Yes & 55.33 & 55.75 & 80.81 & 1544.4 & \underline{82.90} & 73.11 & 87.39 \\
& Task-Related~\cite{lei2026TaskRelated} {\scriptsize (ICLR '26)} & No & 49.15 & \textbf{77.92} & 69.74 & 1438.0 & 79.64 & 67.81 & 85.31\stdv{0.35} \\
\cmidrule(lr){2-10}
& \textbf{HyperPrune} & No & \textbf{59.13} & \underline{76.99} & \textbf{88.30} & \textbf{1652.1} & 82.88 & \textbf{76.40} & \textbf{95.86}\stdv{0.17} \\
\midrule
\multicolumn{10}{l}{\textbf{Retention ratio: 5.6\%} (32 tokens per 576)} \\
& FastV~\cite{chen2024fastv} {\scriptsize (ECCV '24)} & Yes & 40.62 & 57.70 & 46.27 & 1184.1 & 76.20 & 46.05 & 66.91 \\
& DivPrune~\cite{alvar2025divprune} {\scriptsize (CVPR '25)} & Yes & 51.44 & 51.22 & 71.86 & 1444.9 & 78.98 & 65.12 & 80.38 \\
& HoloV~\cite{zou2026don} {\scriptsize (NeurIPS '25)} & Yes & 50.61 & 36.81 & 71.36 & 1393.9 & 75.76 & 66.32 & 76.29 \\
& VLM-Pruner~\cite{Wu_2026_CVPR} {\scriptsize (CVPR '26)} & Yes & \underline{52.66} & 59.87 & 72.73 & \underline{1536.2} & 81.06 & \underline{72.08} & \underline{85.30} \\
& PruneSID~\cite{fang2026pruneSID} {\scriptsize (ICLR '26)} & Yes & 52.64 & 42.15 & \underline{76.15} & 1468.9 & \textbf{81.85} & 71.13 & 81.69 \\
& Task-Related~\cite{lei2026TaskRelated} {\scriptsize (ICLR '26)} & No & 45.19 & \textbf{71.39} & 58.65 & 1329.4 & 77.00 & 55.81 & 76.82\stdv{0.62} \\
\cmidrule(lr){2-10}
& \textbf{HyperPrune} & No & \textbf{57.67} & \underline{69.90} & \textbf{87.97} & \textbf{1587.6} & \underline{81.11} & \textbf{72.42} & \textbf{92.21}\stdv{0.71} \\
\midrule
\multicolumn{10}{l}{\textbf{Retention ratio: 2.8\%} (16 tokens per 576)} \\
& FastV~\cite{chen2024fastv} {\scriptsize (ECCV '24)} & Yes & 37.00 & 36.42 & 16.51 & 1005.3 & 74.17 & 34.79 & 51.52 \\
& DivPrune~\cite{alvar2025divprune} {\scriptsize (CVPR '25)} & Yes & 45.99 & 36.37 & 57.16 & 1242.3 & 74.27 & 54.38 & 68.05 \\
& HoloV~\cite{zou2026don} {\scriptsize (NeurIPS '25)} & Yes & 46.46 & 28.33 & 63.58 & 1212.8 & 74.07 & 56.53 & 67.89 \\
& VLM-Pruner~\cite{Wu_2026_CVPR} {\scriptsize (CVPR '26)} & Yes & 49.46 & 40.76 & 64.52 & 1342.8 & 78.83 & \underline{66.24} & 75.51 \\
& PruneSID~\cite{fang2026pruneSID} {\scriptsize (ICLR '26)} & Yes & \underline{51.89} & 31.15 & \underline{74.21} & \underline{1445.5} & \textbf{81.46} & \textbf{71.74} & \underline{78.71} \\
& Task-Related~\cite{lei2026TaskRelated} {\scriptsize (ICLR '26)} & No & 40.74 & \underline{59.54} & 37.42 & 1186.6 & 74.62 & 43.84 & 64.89\stdv{1.16} \\
\cmidrule(lr){2-10}
& \textbf{HyperPrune} & No & \textbf{54.81} & \textbf{61.14} & \textbf{87.17} & \textbf{1488.4} & \underline{79.16} & \underline{66.24} & \textbf{86.93}\stdv{0.76} \\
\bottomrule
\end{tabular}
\caption{\textbf{State-of-the-art comparison on Qwen2.5-VL-7B across retention ratios.} Performance on GQA, TextVQA (without OCR tokens), POPE (F1), MME-Perception, ScienceQA-IMG, and MMBench-EN at native dynamic resolution. Retention ratios match the LLaVA-1.5 budgets (192, 128, 64, 32, 16 out of 576 tokens); each baseline follows its official budget rule. At 5.6\% and 2.8\%, budget-dependent settings of the baselines are tuned on the same held-out development set as HyperPrune; FastV, which has no official Qwen2.5-VL setting, has its pruning layer selected the same way at every ratio. Rel.\ Acc.\ is the mean, over the six benchmarks, of each score relative to the unpruned backbone. All methods are evaluated in the same harness on the same GPU model. HyperPrune and Task-Related report the mean over 3 training seeds; $\pm$ is the seed standard deviation of their Rel.\ Acc. \textbf{Bold} indicates best result; \underline{underline} indicates second best.}
\label{tab:sota_qwen_full}
\end{table*}

\typeout{get arXiv to do 4 passes: Label(s) may have changed. Rerun}
\end{document}